\documentclass[10pt,twocolumn,letterpaper]{article}
\PassOptionsToPackage{table}{xcolor}
\usepackage[pagenumbers]{cvpr}
\usepackage{cuted}
\usepackage{microtype}
\usepackage{mathtools}
\usepackage{amsthm}
\usepackage{multirow}
\usepackage{makecell}
\usepackage{adjustbox}
\usepackage{colortbl}
\usepackage{pifont}
\usepackage{tcolorbox}
\tcbuselibrary{breakable}
\newcommand{\model}{StreamScribe\xspace}

\newcommand{\suppneedspace}[1]{%
  \par\ifdim\dimexpr\pagegoal-\pagetotal\relax<#1\relax\newpage\fi
}
\newcounter{suppfigureorder}
\newcommand{\suppregisterfigure}[1]{%
  \ifcsname suppfigure@#1\endcsname\else
    \stepcounter{suppfigureorder}%
    \expandafter\xdef\csname suppfigure@#1\endcsname{\arabic{suppfigureorder}}%
  \fi
}
\newcommand{\suppfigurecaption}[2]{%
  \begingroup
    \edef\suppsavedfigure{\arabic{figure}}%
    \setcounter{figure}{\numexpr\csname suppfigure@#1\endcsname-1\relax}%
    \caption{#2}%
    \label{#1}%
    \ifnum\value{figure}<\suppsavedfigure\relax
      \setcounter{figure}{\suppsavedfigure}%
    \fi
  \endgroup
}

\definecolor{cvprblue}{rgb}{0.21,0.49,0.74}
\usepackage[pagebackref,breaklinks,colorlinks,allcolors=cvprblue]{hyperref}
\title{StreamScribe: Streaming Audio-Visual Dense Video Captioning for Long Videos}
\newcommand{\profileauthor}[3]{%
  \href{https://openreview.net/profile?id=~#2}{\textcolor{black}{#1}}\textsuperscript{#3}}
\author{%
  \profileauthor{Yuancheng Wei}{Yuancheng_Wei1}{1}\quad
  \profileauthor{Linli Yao}{Linli_Yao2}{1}\quad
  \profileauthor{Lei Li}{Lei_Li14}{2}\quad
  \profileauthor{Guanyu Chen}{Guanyu_Chen28}{1}\\[2pt]
  \profileauthor{Haojie Zhang}{Haojie_Zhang2}{3}\quad
  \profileauthor{Hao Zhou}{Hao_Zhou8}{4}\quad
  \profileauthor{Fandong Meng}{Fandong_Meng3}{4}\quad
  \profileauthor{Xu Sun}{Xu_Sun1}{1,*}\\[4pt]
  {\normalsize\textsuperscript{1}Peking University\quad
   \textsuperscript{2}The University of Hong Kong}\\
  {\normalsize\textsuperscript{3}South China University of Technology\quad
   \textsuperscript{4}Tencent}}

\hypersetup{pdftitle={StreamScribe: Streaming Audio-Visual Dense Video Captioning for Long Videos},
  pdfauthor={Yuancheng Wei, Linli Yao, Lei Li, Guanyu Chen, Haojie Zhang, Hao Zhou, Fandong Meng, Xu Sun}}

\makeatletter
\g@addto@macro\@maketitle{%
  \begin{minipage}{\textwidth}
    \centering
    \includegraphics[width=\linewidth]{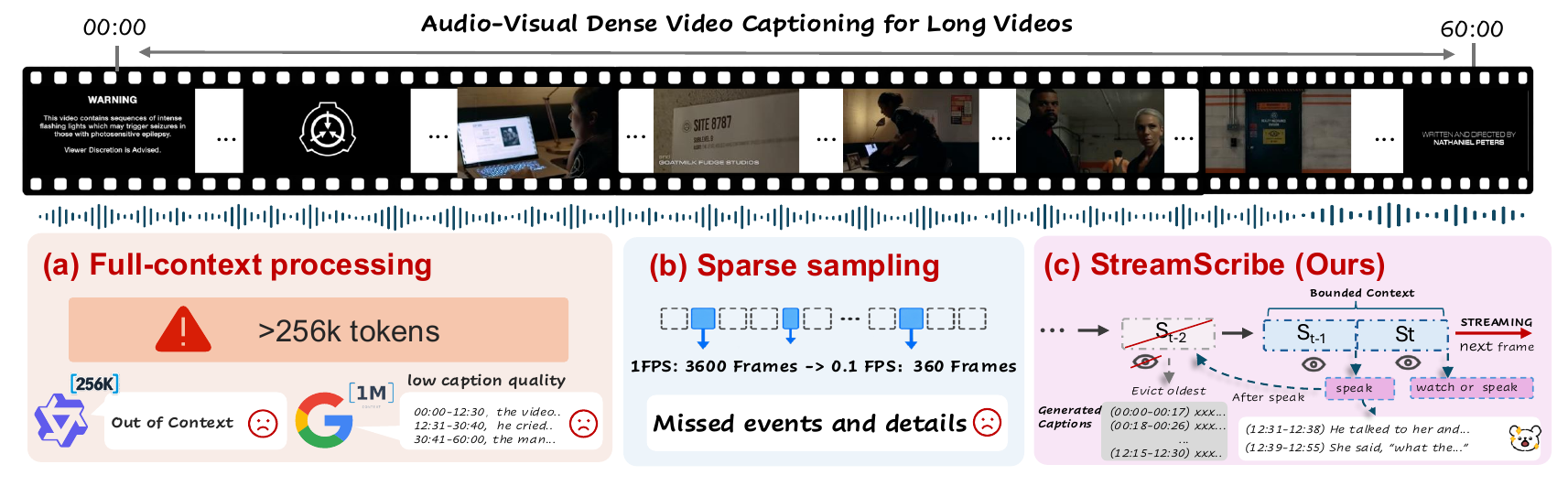}
    \captionof{figure}{\textbf{Dense Video Captioning for Long Videos.} Full-context processing exceeds context limits or degrades quality, while sparse sampling misses events and details. StreamScribe processes streams with bounded context, evicting the oldest segment after each Speak.}
    \label{fig:teaser}
  \end{minipage}\par\medskip
}
\makeatother

\begin{document}
\maketitle
\begingroup
\renewcommand{\thefootnote}{}
\makeatletter
\renewcommand{\@makefntext}[1]{\noindent#1}
\makeatother
\footnotetext[0]{\raggedright
  \textsuperscript{*}Corresponding author.\\
  Contact email: \href{mailto:wyc528813339@gmail.com}{\nolinkurl{wyc528813339@gmail.com}}\\
  Project: \href{https://github.com/wyclike/StreamScribe.git}{\nolinkurl{github.com/wyclike/StreamScribe}}}
\endgroup
\begin{abstract}
Despite recent advances in audio-visual dense video captioning (DVC), existing benchmarks and methods remain largely restricted to short clips under five minutes.
However, real-world videos often last much longer with continuous visual and auditory events, leaving long-form audio-visual DVC systematically unassessed.
To bridge this gap, we introduce \textbf{LongAVCap-Bench}, a benchmark comprising 260 long audio-visual videos (154.7 hours total, averaging 35.7 minutes) with human-verified checklists, evaluated by SODA$_m$ for content coverage and multi-scale Fluency for discourse coherence.
Beyond evaluation, scaling existing models to long videos faces a fundamental dilemma: full-context processing either exceeds context limits or degrades caption quality due to attention dilution over excessive tokens, whereas sparse sampling inevitably misses events and details.
To overcome this challenge, we propose \textbf{\model}, a streaming framework that processes incoming streams frame by frame and emits segment captions at detected semantic boundaries.
\model couples \textbf{Streaming DVC Inference} to maintain a bounded, reusable KV cache over long streams with \textbf{Stream-Consistent Training} to align training context with streaming inference.
Extensive experiments demonstrate that \model achieves state-of-the-art performance, surpassing Gemini 3.6 Flash, while its generated dense descriptions benefit downstream video question answering and generalize across diverse backbones.
\end{abstract}

\section{Introduction}
\label{sec:intro}
Dense video captioning (DVC) aims to localize events in videos and generate detailed, timestamped descriptions~\cite{krishna2017dense}.
This produces temporally aligned, semantically rich caption data and supports applications such as video retrieval~\cite{Chen_2024_CVPR}, summarization~\cite{Lee_2025_CVPR}, and question answering~\cite{timechatcaptioner}.
\begin{table*}[t]
  \centering
    \caption{\textbf{Comparison with existing DVC benchmarks.} B, M, C, R, and S denote BLEU~\cite{papineni2002bleu}, METEOR~\cite{banerjee2005meteor}, CIDEr~\cite{vedantam2015cider}, ROUGE~\cite{lin2004rouge}, and SODA$_c$~\cite{fujita2020soda}, respectively; $^{\dagger}$ indicates evaluation under our multi-judge protocol to improve evaluation robustness.}
  \label{tab:benchmark_comparison}
  \small
  \setlength{\tabcolsep}{6pt}
  \renewcommand{\arraystretch}{1.18}
  \begin{tabular*}{\textwidth}{@{\extracolsep{\fill}}lccccc@{}}
    \toprule
    Benchmark & Domain & Modality & Avg.\ Duration & Avg.\ Segments & Main Metric \\
    \midrule
    ActivityNet Captions~\cite{krishna2017dense} & Human Activity & Video (Short) & 3.0 min & 3.7 & B, M, C, R \\
    YouCook2~\cite{youcook2} & Cooking & Video (Short) & ${\sim}$5 min & 7.7 & B, M, C, R \\
    ViTT~\cite{huang2020multimodal} & Instructional & Video (Short) & 4.2 min & 7.1 & B, M, C, R \\
    LongVALE~\cite{geng2025longvale} & Diverse & Audio-Visual (Short) & $<$4 min & 12.6 & B, M, C, R, S \\
    OmniDCBench~\cite{timechatcaptioner} & Diverse & Audio-Visual (Short) & $<$1 min & 4.2 & SODA$_m$ \\
    \midrule
    \textbf{LongAVCap-Bench (Ours)} & \textbf{Diverse} & \textbf{Audio-Visual (Long)} & \textbf{35.7 min} & \textbf{143.1} & \textbf{SODA$_m^{\dagger}$, Fluency$^{\dagger}$} \\
    \bottomrule
  \end{tabular*}
\end{table*}

Recent multimodal large language models (MLLMs) have advanced DVC from brief visual sentences to rich audio-visual descriptions~\cite{geng2025longvale,timechatcaptioner,padcaptioner}.
However, existing benchmarks and methods still focus on short clips under five minutes~\cite{krishna2017dense,vid2seq,geng2025longvale,timechatcaptioner}, whereas real-world videos such as films, lectures, vlogs, and live broadcasts often last much longer or even form infinite streams.

Extending DVC to such long videos first requires a suitable evaluation benchmark.
However, as shown in \cref{tab:benchmark_comparison}, current DVC benchmarks, including LongVALE~\cite{geng2025longvale} and OmniDCBench~\cite{timechatcaptioner}, only cover short clips and cannot assess whether models maintain fine-grained coverage and narrative coherence across long sequences of events.
To bridge this gap, we construct \textbf{LongAVCap-Bench}, a benchmark of 260 long audio-visual videos totaling 154.7 hours (averaging 35.7 minutes and 143.1 semantic segments per video).
Each segment is obtained through a two-stage segmentation pipeline and annotated with human-verified audio-visual checklists.
Using a multi-judge protocol, LongAVCap-Bench jointly evaluates temporally aligned content coverage via SODA$_m$ and cross-segment discourse quality via multi-scale Fluency.

Beyond evaluation, scaling DVC models to long videos faces a fundamental modeling dilemma (\cref{fig:teaser}).
Full-context processing either exceeds model context limits or suffers from attention dilution over excessive input tokens, making fine-grained details harder to capture~\cite{contextttt2026,hsieh2024ruler,liu2024lostmiddle}.
Meanwhile, sparse frame sampling reduces input length but can skip brief events and intermediate steps of ongoing actions, limiting the detail and temporal continuity of the resulting captions.
Alternatively, streaming video understanding provides a foundation for handling arbitrarily long streams through incremental frame processing and bounded memory~\cite{videollmonline,timechatonline,streamingvlm,livestarpro,minicpmo45}.
Yet adapting this paradigm to long audio-visual DVC faces two key challenges:
(1) continuously appending multimodal and caption tokens still overflows the KV cache over long streams, while naive token-level eviction truncates ongoing events and breaks positional continuity for cache reuse; and
(2) standard causal training exposes the full preceding sequence and monotonically increases token distance from the system prompt, creating a severe mismatch with sliding-window inference.

To address these challenges, we propose \textbf{\model}, a streaming framework that scales to arbitrarily long audio-visual videos.
At each step, \model processes synchronized visual and audio inputs and emits \texttt{<|watch|>} or \texttt{<|speak|>} to dynamically detect semantic boundaries and generate segment captions in real time.
During inference, \model uses \textbf{Streaming DVC Inference}, combining a Segment-Aware Sliding Window and Position Rebasing to maintain a bounded, reusable KV cache without re-prefilling.
During training, it adopts \textbf{Stream-Consistent Training}, which applies a Segment Causal Mask and System-Prompt Replication to align training and inference contexts in a single forward pass.
To support training, we also construct 114K streaming audio-visual DVC samples from 34K diverse videos with no benchmark overlap.

Experiments on LongAVCap-Bench show that \model substantially improves content coverage over strong baselines such as TimeChat-Captioner~\cite{timechatcaptioner} and Gemini 3.6 Flash~\cite{google2026gemini36flash}, while achieving the highest Fluency among open-source models.
Moreover, \model remains competitive on short DVC benchmarks, generalizes across MLLM backbones, and generates detailed captions that benefit downstream short- and long-video question answering.

Our main contributions are threefold:
\begin{itemize}
  \item We build \textbf{LongAVCap-Bench}, a long audio-visual DVC benchmark averaging 35.7 minutes per video, paired with a multi-judge protocol for SODA$_m$ and multi-scale Fluency.
  \item We propose \textbf{\model}, a streaming audio-visual DVC framework integrating Streaming DVC Inference for bounded KV-cache reuse and Stream-Consistent Training for train-test context alignment.
  \item We curate 114K streaming DVC training samples and conduct extensive experiments across long- and short-video DVC, caption-based VideoQA, and diverse backbones, demonstrating strong effectiveness and generalizability.
\end{itemize}

\section{Related Work}
\label{sec:related_work}

\subsection{Dense Video Captioning}
Dense video captioning (DVC) aims to temporally localize events in videos and generate timestamped descriptions to capture both detailed content and temporal structure~\cite{krishna2017dense}.
Existing benchmarks cover visual-only videos in ActivityNet Captions~\cite{krishna2017dense}, YouCook2~\cite{youcook2}, and ViTT~\cite{huang2020multimodal}, as well as audio-visual content in LongVALE~\cite{geng2025longvale} and OmniDCBench~\cite{timechatcaptioner}.
On the modeling side, DVC methods have evolved from proposal-based pipelines~\cite{krishna2017dense} and end-to-end captioning models~\cite{wang2021end,vid2seq} to MLLM-based approaches~\cite{timechatcaptioner,padcaptioner}.
Notably, nearly all prior DVC benchmarks rely on traditional lexical-overlap metrics such as BLEU~\cite{papineni2002bleu}, METEOR~\cite{banerjee2005meteor}, CIDEr~\cite{vedantam2015cider}, and ROUGE~\cite{lin2004rouge}.
Their reliance on lexical overlap makes scores sensitive to differences in wording and description length, limiting their ability to assess the detailed, free-form captions generated by modern MLLMs~\cite{sarto2025captionevaluation,matsuda2025vela}.
To address this issue, TimeChat-Captioner~\cite{timechatcaptioner} builds OmniDCBench and introduces SODA$_m$, an LLM-as-a-judge metric~\cite{zheng2023llmjudge} that evaluates fine-grained checklist coverage under temporal alignment.
Despite these advances, existing DVC benchmarks remain restricted to short videos averaging under five minutes.
In contrast, LongAVCap-Bench extends DVC evaluation to long audio-visual videos, assessing both content coverage and narrative coherence.

\subsection{Streaming Video Understanding}
Streaming video understanding processes incoming video frame by frame and responds using only observed content as the stream unfolds~\cite{videollmonline,zhou2024streaming,omnimmi,timechatonline,streamingvlm,livestarpro}.
By maintaining a bounded memory over time, this streaming paradigm makes it possible to process videos of arbitrary or even infinite duration, serving as the foundation of our framework.
Existing streaming video MLLMs, such as VideoLLM-online~\cite{videollmonline} and TimeChat-Online~\cite{timechatonline}, primarily target online question answering.
Although recent models like StreamingVLM~\cite{streamingvlm} and LiveStarPro~\cite{livestarpro} support streaming narration or proactive interaction, they mainly produce brief, coarse-grained commentary triggered at specific salient moments (e.g., a shot on goal in a soccer match) rather than comprehensive segment-level descriptions.
Meanwhile, prior studies on streaming DVC~\cite{zhou2024streaming,muksimova2025cmstrode,tang2026takusen} propose dedicated streaming models for this task, but are only validated on traditional short-video DVC benchmarks.
In contrast, \model extends streaming DVC to long audio-visual videos with detailed, segment-level captions.

\section{LongAVCap-Bench}
\label{sec:task_and_eval}
\begin{figure*}[t]
  \centering
  \includegraphics[width=\linewidth]{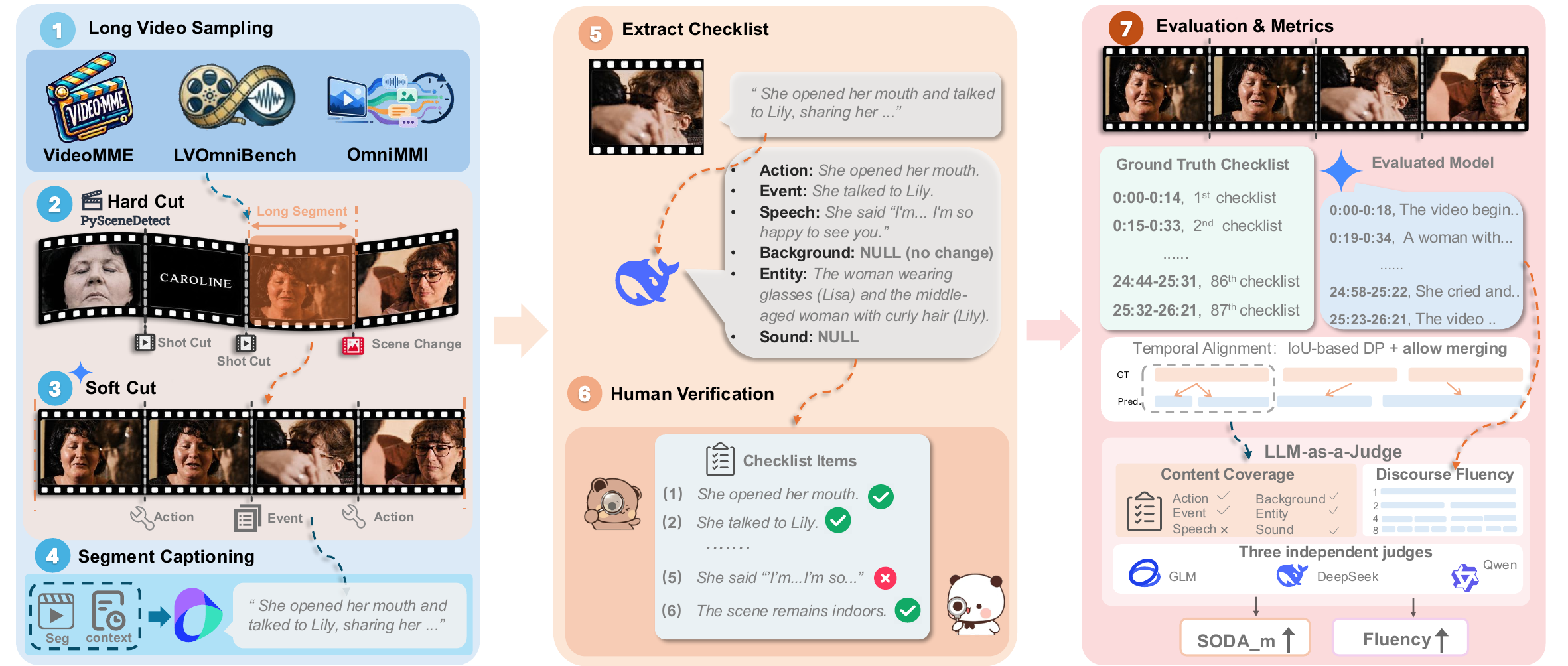}
  \caption{\textbf{Benchmark construction and evaluation pipeline.} Long videos undergo visual and semantic segmentation, followed by contextual captioning, checklist extraction, and human verification. Evaluation measures temporally aligned content coverage with SODA$_m$ and discourse quality with Fluency.}
  \label{fig:benchmark_construction}
\end{figure*}
To evaluate dense captioning of long audio-visual videos, we construct LongAVCap-Bench and detail its task formulation, construction pipeline, statistics, and evaluation metrics.

\subsection{Task Definition}
\label{subsec:task_definition}
Given a video with synchronized visual and audio inputs, the task is to generate detailed descriptions of its successive semantic segments.
A semantic segment captures a coherent event, action sequence, or scene, with boundaries indicated by meaningful content changes or transitions between scenes or shots.
Formally, the output is a sequence of timestamped captions $\mathcal{C}=\{(s_i,e_i,c_i)\}_{i=1}^{M}$, where $M$ is the number of predicted semantic segments and $c_i$ describes the content within the temporal interval $[s_i,e_i]$.
These captions follow temporal order and collectively describe the video's visual and auditory content.

To assess how well these captions capture the video's visual and auditory content, we evaluate their coverage along six dimensions.
\emph{Background} characterizes the scene and environment, while \emph{Event} describes major happenings and their progression.
\emph{Action} covers the concrete behaviors of people or objects, and \emph{Entity} describes salient participants, objects, and their attributes.
\emph{Speech} and \emph{Sound} cover dialogue or narration and salient non-speech sound events, respectively.

\subsection{Benchmark Construction}
\label{subsec:benchmark_dataset}
\paragraph{Video collection and segmentation.}
To cover diverse long-form audio-visual content, we collect videos from VideoMME~\cite{videomme}, LVOmniBench~\cite{lvomnibench}, and OmniMMI~\cite{omnimmi} spanning five categories: DIY \& Cooking, Lifestyle, Film \& TV, Record, and Knowledge.
We sample videos lasting at least 20 minutes with audio tracks and a resolution of at least 720p, then divide them into semantic units through a two-stage segmentation process.
We first use PySceneDetect~\cite{castellano2014pyscenedetect} to split videos at visual transitions such as scene changes and shot cuts, merging clips shorter than 3 seconds with adjacent ones to avoid excessive fragmentation.
Then we use Gemini 3.6 Flash~\cite{google2026gemini36flash} to examine clips longer than 30 seconds and further divide them at meaningful event, action, or content changes when needed, following the semantic segmentation approach of TimeChat-Captioner~\cite{timechatcaptioner}.
This process yields segments no longer than 1 minute.

\paragraph{Annotation and verification.}
Producing detailed human-written captions for long videos is labor-intensive and costly, so we adopt model-assisted annotation with human verification (\cref{fig:benchmark_construction}).
For each clip, Doubao-Seed-2.0-Lite~\cite{bytedanceseed2026seed2} generates a detailed caption from the current audio-visual input and preceding captions to maintain consistent entity references and narrative continuity.
An LLM (DeepSeek-V4-Flash-202605~\cite{deepseekai2026deepseekv4}) then extracts checklist items along the six dimensions defined in \cref{subsec:task_definition}, forming ground-truth annotations $\mathrm{GT}=\{(s_i,e_i,\mathcal{E}_i)\}_{i=1}^{L}$, where $\mathcal{E}_i$ is the checklist for reference segment $i$.
Each checklist is reviewed against the corresponding video by at least two human annotators, who correct or remove inaccurate items.
When their assessments differ, the author team adjudicates the disputed items.
Through this review process, 9.1\% of the generated checklist items are ultimately corrected or removed.
Prompts and verification details are in Appendices~\ref{sec:prompts} and~\ref{subsec:human_anno}.

\subsection{Benchmark Statistics}
\label{subsec:benchmark_statistics}
The final benchmark comprises 260 long audio-visual videos, including 168 from LVOmniBench~\cite{lvomnibench}, 60 from VideoMME~\cite{videomme}, and 32 from OmniMMI~\cite{omnimmi}.
Together, these videos span 154.7 hours with an average duration of 35.7 minutes.
After segmentation, each video contains an average of 143.1 semantic segments with a mean duration of 15.0 seconds per segment.

\subsection{Evaluation Metrics}
\label{subsec:eval_metrics}
We report SODA$_m$ for temporally aligned content coverage and Fluency for linguistic and discourse quality.

\paragraph{SODA$_m$.}
Following TimeChat-Captioner~\cite{timechatcaptioner}, we first align predicted segments with reference segments using temporal-IoU-based dynamic programming, allowing many-to-one alignments by merging consecutive predictions.
For each resulting group, we concatenate the predicted captions chronologically and use LLM-as-a-judge~\cite{zheng2023llmjudge} to assess their coverage of the reference checklist.
This yields a score $r_{ik}\in\{0,0.25,0.5,0.75,1\}$ for each applicable item $k$ in group $i$, ranging from absent to complete coverage.
We average these scores over the $K_i$ applicable items to obtain the group score $q_i$ and compute the video-level score as
\begin{equation}
  q_i=\frac{1}{K_i}\sum_{k=1}^{K_i}r_{ik},
  \qquad
  \mathrm{SODA}_m(v)=\frac{2\sum_{i=1}^{G}q_i}{L+G}\times100\%,
  \label{eq:soda_m}
\end{equation}
where $L$ is the number of evaluable reference segments and $G$ is the number of successfully scored groups.
Using the same calculation, we report category scores based on the relevant checklist items and reference segments, and an overall score based on all applicable items.

\paragraph{Fluency.}
To assess the linguistic and discourse quality of generated captions, we evaluate fluency at multiple scales that capture both global narrative coherence and local transitions.
For a video with $n_v$ predicted segments, we partition its caption sequence into $s$ contiguous blocks with approximately equal segment counts for each $s\in\mathcal{S}_v=\{1,2,4,8\}\cap[1,n_v]$.
Using only the timestamped captions, an LLM judge assigns each block a holistic integer score from 1 to 5 based on repetition, cross-segment transitions, consistency, fragmentation, grammar, and temporal coherence.
We then average the block scores within each scale and equally across scales:
\begin{equation}
  \mathrm{Fluency}(v)=\frac{1}{|\mathcal{S}_v|}
  \sum_{s\in\mathcal{S}_v}\frac{1}{s}\sum_{p=1}^{s}f_{v,s,p},
  \label{eq:fluency}
\end{equation}
where $f_{v,s,p}$ is the score for block $p$ at scale $s$.

\paragraph{Multi-judge scoring.}
Since both metrics rely on LLM-as-a-judge~\cite{zheng2023llmjudge}, we aggregate independent assessments from multiple judges to improve evaluation reliability and robustness.
Specifically, we use DeepSeek-V4-Flash-202605~\cite{deepseekai2026deepseekv4}, Qwen3.8-Flash~\cite{qwen3.8flashnext}, and GLM-5.3-Flash~\cite{zhipu2026glm} as judge models.
For each metric, we first average each judge's scores equally over its videos, then take the arithmetic mean of the three judge-level scores.
Full prompts, the Fluency rubric, and scoring examples are in Appendices~\ref{sec:prompts} and~\ref{subsec:evaluation_details}.

\section{\model Framework}
\label{sec:method}
\begin{figure*}[t]
  \centering
  \includegraphics[width=\linewidth]{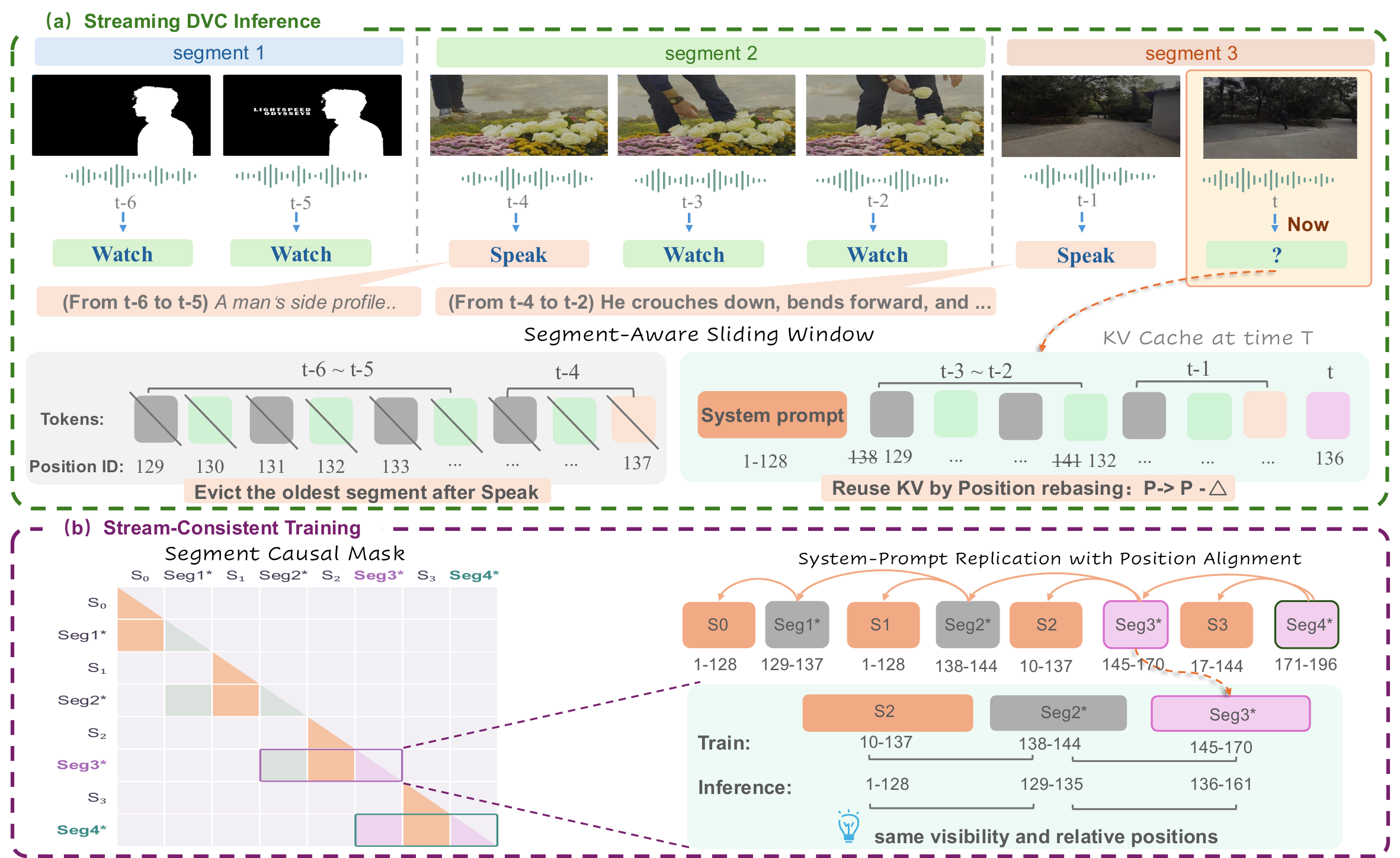}
  \caption{\textbf{Overview of the streaming dense video captioning framework.} (a) Streaming inference uses Watch/Speak decisions, a segment-aware sliding window, and KV-cache reuse with Position Rebasing. (b) Stream-consistent training combines a Segment Causal Mask with System-Prompt Replication and position alignment to match inference-time visibility and relative positions.}
  \label{fig:method_overview}
\end{figure*}
To generate dense captions for long audio-visual streams, \model processes incoming frames while retaining recent semantic segments, with training tailored to this limited context (\cref{fig:method_overview}).

\subsection{Overall Architecture}
\label{subsec:overall_architecture}
Inspired by streaming video understanding~\cite{videollmonline,timechatonline,streamingvlm,minicpmo45}, \model processes incoming video frame by frame with synchronized audio and controls its behavior by generating two special tokens, \texttt{<|watch|>} and \texttt{<|speak|>}, at each step $t$.
When a semantic boundary is detected between $t-1$ and $t$, the model emits \texttt{<|speak|>} followed by the caption for the completed segment.
Otherwise, it emits \texttt{<|watch|>} and continues processing incoming audio-visual inputs.

\subsection{Training Data Collection}
\label{subsec:method_training_data}
We sample 34K audio-visual videos from the training splits of TimeChat-Captioner~\cite{timechatcaptioner}, YouCook2~\cite{youcook2}, LongVALE~\cite{geng2025longvale}, Omni-Sets~\cite{omnisets}, and ActivityNet~\cite{activitynet} without overlap with the evaluation benchmarks, and apply the segmentation and caption generation pipeline in \cref{subsec:benchmark_dataset} to construct 114K training samples of up to 2 minutes each.
Each sample is formatted as an interleaved stream where \texttt{<|speak|>} and the preceding segment's caption are placed at segment boundaries, and \texttt{<|watch|>} is inserted at all other steps.
Details are in Appendix~\ref{subsec:training_data}.

\subsection{Streaming DVC Inference}
\label{subsec:streaming_inference}
\begin{table*}[t]
  \centering
  \caption{Dense video captioning results on LongAVCap-Bench, grouped by inference paradigm. Fluency and SODA$_m$ are averaged over three judges: DeepSeek-V4-Flash-202605~\cite{deepseekai2026deepseekv4}, Qwen3.8-Flash~\cite{qwen3.8flashnext}, and GLM-5.3-Flash~\cite{zhipu2026glm}. Under fixed-window processing, general models use one-minute windows with tuned history from up to three preceding windows. Specialist captioning models follow their official settings. A+V and V denote audio-visual and visual-only inputs, respectively, and $\dagger$ indicates commercial models.}
  \label{tab:long_dvc}
  \definecolor{mainoverallbg}{RGB}{239,233,247}
  \definecolor{mainoffline}{RGB}{220,145,145}
  \definecolor{mainonline}{RGB}{137,190,149}
  \footnotesize
  \setlength{\tabcolsep}{1.5pt}
  \renewcommand{\arraystretch}{1.18}
  \begin{tabular*}{\textwidth}{@{\extracolsep{\fill}}lcl*{8}{c}>{\columncolor{mainoverallbg}}c@{}}
    \toprule
    \multirow{2}{*}{Method} & \multirow{2}{*}{Online} & \multirow{2}{*}{Modality} & \multirow{2}{*}{FPS} & \multirow{2}{*}{\shortstack{Fluency $\uparrow$\\(3-judge avg.)}} & \multicolumn{7}{c}{SODA$_m$ $\uparrow$ (3-judge avg.)} \\
    \cmidrule(lr){6-12}
    & & & & & Backgr. & Event & Action & Entity & Speech & Sound & Overall \\
    \midrule
    \multicolumn{12}{c}{\textbf{Full-context processing or sparse sampling}} \\
    \midrule
    Gemini 3.6 Flash$^{\dagger}$~\cite{google2026gemini36flash} & \textcolor{mainoffline}{$\times$} & A+V & 1 & \textbf{4.57} & 7.98 & 15.83 & 9.64 & 9.12 & 25.60 & 15.46 & 13.51 \\
    Gemini 3.6 Flash$^{\dagger}$~\cite{google2026gemini36flash} & \textcolor{mainoffline}{$\times$} & A+V & 0.5 & 4.44 & 7.54 & 11.79 & 9.18 & 8.56 & 24.06 & 15.96 & 12.45 \\
    Gemini 3.6 Flash$^{\dagger}$~\cite{google2026gemini36flash} & \textcolor{mainoffline}{$\times$} & A+V & 0.1 & \underline{4.46} & 5.56 & 9.86 & 7.72 & 6.55 & 20.97 & 13.08 & 10.60 \\
    Gemini 3.1 Pro Preview$^{\dagger}$~\cite{google2026gemini31pro} & \textcolor{mainoffline}{$\times$} & A+V & 1 & 4.34 & 7.21 & 12.56 & 10.15 & 9.50 & 22.04 & 7.42 & 11.95 \\
    \midrule
    \multicolumn{12}{c}{\textbf{Fixed-window processing}} \\
    \midrule
    Gemini 3.6 Flash$^{\dagger}$~\cite{google2026gemini36flash} & \textcolor{mainoffline}{$\times$} & A+V & 1 & 4.35 & 18.50 & 29.88 & 29.42 & 24.76 & \underline{58.83} & \underline{27.87} & 33.03 \\
    Qwen3.5-Omni-Flash$^{\dagger}$~\cite{team2026qwen3} & \textcolor{mainoffline}{$\times$} & A+V & 2 & 2.90 & 26.74 & 29.19 & 28.88 & 27.66 & 32.22 & 21.57 & 28.67 \\
    MiniCPM-O-4.5 (9B)~\cite{minicpmo45} & \textcolor{mainoffline}{$\times$} & A+V & 1 & 2.36 & 20.11 & 22.88 & 21.75 & 23.46 & 17.51 & 5.42 & 20.55 \\
    Qwen2.5-Omni-3B~\cite{qwen2d5omni} & \textcolor{mainoffline}{$\times$} & A+V & 2 & 1.05 & 3.57 & 4.08 & 4.86 & 5.23 & 4.55 & 1.15 & 4.37 \\
    Qwen2.5-Omni-7B~\cite{qwen2d5omni} & \textcolor{mainoffline}{$\times$} & A+V & 2 & 1.16 & 12.26 & 10.58 & 12.27 & 14.10 & 7.12 & 2.74 & 10.85 \\
    Qwen3-Omni-30B-A3B~\cite{Qwen3-Omni} & \textcolor{mainoffline}{$\times$} & A+V & 2 & 1.22 & 13.60 & 10.13 & 14.81 & 15.00 & 15.55 & 12.70 & 13.89 \\
    TimeChat-Captioner (7B)~\cite{timechatcaptioner} & \textcolor{mainoffline}{$\times$} & A+V & 2 & 3.54 & \underline{44.00} & \underline{35.28} & \underline{31.78} & \underline{31.40} & \textbf{61.27} & 26.43 & \underline{39.47} \\
    PadCaptioner (3B)~\cite{padcaptioner} & \textcolor{mainoffline}{$\times$} & A+V & 2 & 1.12 & 30.24 & 20.44 & 22.11 & 30.69 & 41.22 & 14.31 & 28.30 \\
    \midrule
    \multicolumn{12}{c}{\textbf{Streaming video processing}} \\
    \midrule
    StreamingVLM (7B)~\cite{streamingvlm} & \textcolor{mainonline}{$\checkmark$} & V & 2 & 2.31 & 0.60 & 1.42 & 1.20 & 1.11 & - & - & 1.20 \\
    LiveStarPro (8B)~\cite{livestarpro} & \textcolor{mainonline}{$\checkmark$} & V & 1 & 1.43 & 4.34 & 6.43 & 6.65 & 8.88 & - & - & 6.96 \\
    StreamScribe (9B) (ours) & \textcolor{mainonline}{$\checkmark$} & A+V & 1 & 3.82 & \textbf{49.39} & \textbf{43.00} & \textbf{42.72} & \textbf{45.90} & 58.47 & \textbf{28.31} & \textbf{47.13} \\
    \bottomrule
  \end{tabular*}
\end{table*}

During streaming inference over long videos, continuously appending tokens to the KV cache quickly exhausts memory and exceeds the model's context limit.
To maintain a bounded and reusable KV cache without re-prefilling, we introduce a Segment-Aware Sliding Window coupled with Position Rebasing.

\paragraph{Segment-Aware Sliding Window.}
To limit KV-cache growth over long streams without cutting off an ongoing event or its caption generation, we slide the cache window by complete semantic segments rather than fixed token counts.
Let $S$ denote the system prompt and $Z_k$ denote all tokens of segment $k$, including its audio-visual inputs, control tokens, and generated caption.
When processing segment $k$ at step $t$, the window retains $S$, up to $N$ preceding segments, and the current segment up to step $t$:
\begin{equation}
  \mathcal{W}_{k,t}=[S;Z_{h_k:k-1};Z_k^{\leq t}],
  \qquad h_k=\max(1,k-N).
  \label{eq:semantic_window}
\end{equation}
Once \texttt{<|speak|>} generation finishes for segment $k$, we evict segments older than the latest $N$ completed ones while keeping $S$ intact.

\paragraph{Position Rebasing.}
Simply removing old segments from the cache leaves a gap in position IDs, causing subsequent token positions to still grow without bound and move farther from the system prompt.
Following Proact-VL~\cite{proactvl} and MiniCPM-O-4.5~\cite{minicpmo45}, we shift all retained content tokens left by the removed length $\Delta$ (from $p$ to $p'=p-\Delta$) while keeping $S$ fixed.
Specifically, we update each cached key $\mathbf{k}_p$ at every layer via rotary positional encoding (RoPE)~\cite{su2024roformer}:
\begin{equation}
  \mathbf{k}'_{p'}=R(p')R(p)^{-1}\mathbf{k}_p
  =R(-\Delta)\mathbf{k}_p,
  \label{eq:position_rebasing}
\end{equation}
where $R(\cdot)$ is the rotary transformation.
Cached values stay unchanged, and new tokens continue from rebased positions.

\subsection{Stream-Consistent Training}
\label{subsec:training}
Standard causal training exposes the entire preceding sequence and monotonically increases token distance from the system prompt, creating a train-test discrepancy with our sliding-window inference.
We bridge this gap with a Segment Causal Mask and System-Prompt Replication (\cref{fig:method_overview}b).

\paragraph{Segment Causal Mask.}
To match inference-time context visibility within a single parallel teacher-forced forward pass, we restrict the attention of any content token in segment $k$ to its own system-prompt copy $S^{(k)}$, the preceding $N$ segments ($Z_{h_k:k-1}$), and the current segment up to that token.
All earlier segments, future tokens, and other system-prompt copies are masked out, while each $S^{(k)}$ attends causally only to itself.

\paragraph{System-Prompt Replication.}
Because Position Rebasing keeps retained segments immediately adjacent to the system prompt during inference, a single shared prompt at the sequence start during training would distort relative positional distances for later segments.
To eliminate this positional mismatch, we prepend a replicated system prompt $S^{(k)}$ (of length $L_S$) before each segment $k$ and assign its logical positions immediately before the earliest retained segment $h_k$ (starting at $P_{h_k}$):
\begin{equation}
  \operatorname{pos}(S^{(k)})
  =[P_{h_k}-L_S,\,P_{h_k}-1],
  \label{eq:system_replication}
\end{equation}
while content tokens keep continuous position IDs.
We optimize the model with standard SFT loss under these attention and positional constraints.

\section{Experiments}
\label{sec:experiments}

\subsection{Experimental Setup}
\label{subsec:experimental_setup}
\begin{table*}[t]
  \centering
  \caption{\textbf{Caption-based VideoQA results across short and long video benchmarks.} DeepSeek-V4-Flash-202605~\cite{deepseekai2026deepseekv4} (D), Qwen3.8-Flash~\cite{qwen3.8flashnext} (Q), and GLM-5.3-Flash~\cite{zhipu2026glm} (G) answer questions solely from the generated captions.}
  \label{tab:caption_qa}
  \footnotesize
  \setlength{\tabcolsep}{2pt}
  \renewcommand{\arraystretch}{1.65}
\begin{tabular*}{\textwidth}{@{\extracolsep{\fill}}l*{16}{c}>{\columncolor{black!7}}c@{}}
\toprule
\addlinespace[3pt]
\multirow{2}{*}{Captioner} & \multicolumn{4}{c}{DailyOmni} & \multicolumn{4}{c}{WorldSense} & \multicolumn{4}{c}{VideoMME ($>20$ min)} & \multicolumn{4}{c}{LVOmniBench ($>20$ min)} & \textbf{Overall} \\
\cmidrule(lr){2-5}\cmidrule(lr){6-9}\cmidrule(lr){10-13}\cmidrule(lr){14-17}
& D & Q & G & Avg. & D & Q & G & Avg. & D & Q & G & Avg. & D & Q & G & Avg. & \textbf{Avg.} \\
\midrule
\addlinespace[2pt]
Gemini 3.6 Flash & \underline{61.54} & \underline{65.24} & \underline{65.58} & \underline{64.12} & \underline{47.26} & \underline{50.16} & \underline{51.26} & \underline{49.56} & \underline{77.18} & \textbf{76.61} & \underline{80.45} & \textbf{78.08} & \underline{40.62} & 39.81 & \underline{47.28} & 42.57 & \underline{58.58} \\
Qwen3-Omni-30B-A3B & 59.73 & 62.99 & 63.16 & 61.96 & 44.33 & 45.30 & 46.60 & 45.41 & 67.01 & 65.08 & 69.60 & 67.23 & 37.36 & 37.09 & 37.64 & 37.36 & 52.99 \\
TimeChat-Captioner & 61.07 & 63.99 & 63.74 & 62.93 & 46.63 & 50.09 & 48.55 & 48.42 & 71.53 & \underline{75.59} & 76.05 & 74.39 & 39.40 & \underline{42.53} & 45.38 & 42.44 & 57.05 \\
MiniCPM-O-4.5 & 59.48 & 63.49 & 63.24 & 62.07 & 44.20 & 48.27 & 48.01 & 46.83 & 71.75 & 73.56 & 75.03 & 73.45 & 39.67 & \textbf{44.16} & 46.20 & \underline{43.34} & 56.42 \\
\midrule
StreamScribe (ours) & \textbf{67.64} & \textbf{68.56} & \textbf{68.31} & \textbf{68.17} & \textbf{50.21} & \textbf{52.08} & \textbf{53.85} & \textbf{52.05} & \textbf{77.51} & 74.69 & \textbf{80.68} & \underline{77.63} & \textbf{44.57} & \textbf{44.16} & \textbf{52.85} & \textbf{47.19} & \textbf{61.26} \\
\bottomrule
\end{tabular*}
\end{table*}

\paragraph{Benchmarks and metrics.}
We evaluate long audio-visual DVC on LongAVCap-Bench and report SODA$_m$ and Fluency averaged over the three judges (\cref{subsec:eval_metrics}).

\paragraph{Baseline.}
Our comparison covers four groups of models.
\textbf{Commercial models} include Gemini 3.6 Flash~\cite{google2026gemini36flash}, Gemini 3.1 Pro Preview~\cite{google2026gemini31pro}, and Qwen3.5-Omni-Flash~\cite{team2026qwen3}.
\textbf{Open source models} include MiniCPM-O-4.5~\cite{minicpmo45}, Qwen2.5-Omni-3B/7B~\cite{qwen2d5omni}, and Qwen3-Omni-30B-A3B~\cite{Qwen3-Omni}.
\textbf{Specialist captioning models} include TimeChat-Captioner~\cite{timechatcaptioner} and PadCaptioner~\cite{padcaptioner}, which are specifically trained for dense captioning.
We also assess \textbf{streaming video models} capable of processing long videos incrementally and generating captions, including StreamingVLM~\cite{streamingvlm} and LiveStarPro~\cite{livestarpro}.

\paragraph{Inference Settings.}
We evaluate three inference paradigms: \textbf{(1) Full-context and sparse sampling}, where videos are sampled at 1 FPS by default alongside sparse variants at 0.5 and 0.1 FPS; \textbf{(2) Streaming processing}, where models incrementally process incoming frames to generate captions as the video unfolds; and \textbf{(3) Fixed-window processing}, which caps the input length per call to stay within each model's maximum context window.
For general models under fixed-window processing, videos are partitioned into 1-minute windows, each collected in full before prefilling and generation, with captions from up to 3 preceding windows provided as context.
For each general model, we evaluate different historical window settings on a 32-video subset and select the best setting for full evaluation (Appendix~\ref{subsec:context_selection}), whereas specialist captioning models follow their official inference settings.
For the short DVC and caption-based VideoQA experiments, all baselines use fixed-window processing, which yields the strongest baseline SODA$_m$ results in the main comparison (\cref{tab:long_dvc}).

\paragraph{Input Details.}
By default, videos are sampled at 1 FPS (or 2 FPS for Qwen-based models) with frame resolutions capped at $448\times448$ pixels, whereas specialist captioning and streaming models adhere to their official sampling configurations.
For prompting, we apply a unified captioning prompt across general models while retaining the official prompts for specialist models (see Appendix~\ref{sec:prompts} for full templates).

\paragraph{Implementation.}
We build \model on MiniCPM-O-4.5~\cite{minicpmo45}, freezing its visual and audio encoders while fine-tuning the LLM and modality projectors via stream-consistent training (\cref{subsec:training}) for 2 epochs (AdamW, learning rate $5\times10^{-5}$, batch size 64, max length 20K tokens).
During inference, we set $N=1$ by default to retain one preceding segment alongside the current one (Appendix~\ref{subsec:ablation_n} shows that performance is insensitive to $N$).

\subsection{Main Results on LongAVCap-Bench}
\label{subsec:long_dvc_results}

\paragraph{Overall Performance.}
As shown in \cref{tab:long_dvc}, \model achieves the highest overall SODA$_m$ of 47.13, outperforming TimeChat-Captioner (39.47) by 7.66 and fixed-window Gemini 3.6 Flash (33.03) by 14.10, while also leading all evaluated open-source models in Fluency at 3.82.
Compared to its base model MiniCPM-O-4.5, \model yields substantial gains of +26.58 in SODA$_m$ and +1.46 in Fluency, demonstrating the effectiveness of our streaming framework.

\paragraph{Fine-grained Content Coverage.}
\model leads in five out of six content categories (\emph{Background}, \emph{Event}, \emph{Action}, \emph{Entity}, and \emph{Sound}).
Compared to TimeChat-Captioner, it achieves the most pronounced SODA$_m$ gains in \emph{Entity} (+14.50), \emph{Action} (+10.94), and \emph{Event} (43.00 vs.\ 35.28), demonstrating substantially richer capture of dynamic interactions and key visual elements.

\paragraph{Impact of inference paradigms.}
Processing the entire video at 1 FPS gives Gemini 3.6 Flash the highest Fluency of 4.57 but a SODA$_m$ of 13.51, revealing limited fine-grained coverage over long contexts.
Sparse sampling reduces input length at the cost of visual details, with SODA$_m$ falling to 12.45 (0.5 FPS) and 10.60 (0.1 FPS).
Fixed-window processing improves SODA$_m$ to 33.03 by bounding the input context, but delays caption generation until each 1-minute window ends and can split ongoing events across calls.
\model instead emits captions incrementally with a segment-aware window, achieving richer content coverage (SODA$_m$ of 47.13) and high Fluency (3.82).

\subsection{Caption-Based Video Question Answering}
\label{subsec:caption_qa_results}

To further assess caption quality, we follow the caption-based VideoQA protocol of TimeChat-Captioner~\cite{timechatcaptioner}, where LLMs answer questions solely from generated captions.
We evaluate short-video QA on DailyOmni~\cite{dailyomni} and WorldSense~\cite{worldsense_av}, each averaging under five minutes.
For long-video QA, we sample subsets of VideoMME~\cite{videomme} and LVOmniBench~\cite{lvomnibench} containing videos longer than 20 minutes.
For each captioning model, we give the same generated captions to DeepSeek-V4-Flash-202605~\cite{deepseekai2026deepseekv4}, Qwen3.8-Flash~\cite{qwen3.8flashnext}, and GLM-5.3-Flash~\cite{zhipu2026glm} and report their QA accuracy.

As shown in \cref{tab:caption_qa}, \model achieves the highest overall accuracy of 61.26, exceeding Gemini 3.6 Flash (58.58) by 2.68 and TimeChat-Captioner (57.05) by 4.21.
Furthermore, it ranks first on three of the four benchmarks (DailyOmni, WorldSense, and LVOmniBench), demonstrating consistent effectiveness across short and long videos.

\subsection{Results on Short DVC Benchmarks}
\label{subsec:short_dvc_results}
\begin{table}[!t]
  \centering
  \caption{\textbf{Results on short audio-visual DVC benchmarks.} Both benchmarks use SODA$_m$: OmniDCBench uses Gemini 2.5 Flash~\cite{comanici2025gemini} as the judge following its official setup~\cite{timechatcaptioner}, and LongVALE reports the three-judge average as in \cref{tab:long_dvc}. $\ddagger$ denotes results reported in OmniDCBench~\cite{timechatcaptioner}.}
  \label{tab:short_dvc}
  \small
  \setlength{\tabcolsep}{3pt}
  \renewcommand{\arraystretch}{1.10}
  \begin{tabular*}{\linewidth}{@{\extracolsep{\fill}}lcc@{}}
    \toprule
    Method & OmniDCBench & LongVALE \\
    \midrule
    Gemini 3.6 Flash~\cite{google2026gemini36flash} & \textbf{35.26} & \underline{47.49} \\
    Qwen3-Omni-30B-A3B~\cite{Qwen3-Omni} & 14.30$^{\ddagger}$ & 33.99 \\
    TimeChat-Captioner~\cite{timechatcaptioner} & \underline{35.00}$^{\ddagger}$ & 40.07 \\
    MiniCPM-O-4.5~\cite{minicpmo45} & 20.07 & 37.33 \\
    \midrule
    StreamScribe (ours) & 31.39 & \textbf{52.04} \\
    \bottomrule
  \end{tabular*}
\end{table}

We further evaluate \model on short audio-visual DVC benchmarks: OmniDCBench~\cite{timechatcaptioner} and LongVALE~\cite{geng2025longvale}.
For LongVALE, we retain its ground-truth segments and extract content checklists to evaluate all models under our SODA$_m$ protocol (\cref{subsec:eval_metrics}).
OmniDCBench follows its official setup with Gemini 2.5 Flash~\cite{comanici2025gemini} as the judge.
As shown in \cref{tab:short_dvc}, \model achieves the highest SODA$_m$ of 52.04 on LongVALE and a competitive 31.39 on OmniDCBench, demonstrating strong performance on short audio-visual videos as well.

\subsection{Ablation Studies}
\label{subsec:ablations}
\begin{table}[t]
  \centering
  \caption{\textbf{Component ablations on LongAVCap-Bench.} SFT: supervised fine-tuning; SCM: Segment Causal Mask; SR: System-Prompt Replication; SASW: Segment-Aware Sliding Window; PR: Position Rebasing; OOC: out of context.}
  \label{tab:ablation_method}
  \footnotesize
  \setlength{\tabcolsep}{2pt}
  \renewcommand{\arraystretch}{1.05}
\begin{tabular*}{\linewidth}{@{\extracolsep{\fill}}ll*{3}{c}@{}}
\toprule
Training / Model & Inference & OOC & Fluency & SODA$_m$ \\
\midrule
MiniCPM-O-4.5 & Direct (Full-context) & Yes & -- & -- \\
\midrule
\multirow{3}{*}{SFT} & Direct (Full-context) & Yes & -- & -- \\
 & SASW & No & 2.67 & 32.06 \\
 & SASW + PR & No & 3.78 & 42.11 \\
\midrule
SFT + SCM & SASW + PR & No & 3.79 & 45.07 \\
SFT + SCM + SR & SASW + PR & No & \textbf{3.82} & \textbf{47.13} \\
\bottomrule
\end{tabular*}
\end{table}

\paragraph{Inference and training components.}
\Cref{tab:ablation_method} ablates our core designs on LongAVCap-Bench.
While direct inference triggers out-of-context errors, combining SFT with Segment-Aware Sliding Window inference and Position Rebasing resolves overflow and lifts SODA$_m$ to 42.11 and Fluency to 3.78, confirming the need for position alignment during KV-cache reuse.
Incorporating our stream-consistent training designs, Segment Causal Mask and System-Prompt Replication, further boosts SODA$_m$ by +5.02 to 47.13 and Fluency to 3.82, validating the effectiveness of aligning training context with streaming inference.

\subsection{Generalization Across Model Backbones}
\label{subsec:model_backbones}

\Cref{tab:model_transfer} evaluates our streaming framework on MiniCPM-O-4.5~\cite{minicpmo45} and Qwen2.5-Omni-3B/7B~\cite{qwen2d5omni}.
Across all three backbones, our method yields substantial improvements in both SODA$_m$ and Fluency, confirming effective generalization across model families and scales.

\begin{table}[!ht]
  \centering
  \caption{\textbf{Generalization across model backbones on LongAVCap-Bench.} Baseline denotes fixed-window inference.}
  \label{tab:model_transfer}
  \definecolor{transferoffline}{RGB}{220,145,145}
  \definecolor{transferonline}{RGB}{137,190,149}
  \footnotesize
  \setlength{\tabcolsep}{2pt}
  \renewcommand{\arraystretch}{1.10}
  \begin{tabular*}{\linewidth}{@{\extracolsep{\fill}}llccc@{}}
    \toprule
    Backbone & Setting & Online & Fluency & SODA$_m$ \\
    \midrule
    \multirow{2}{*}{MiniCPM-O-4.5} & Baseline & \textcolor{transferoffline}{$\times$} & 2.36 & 20.55 \\
    & StreamScribe & \textcolor{transferonline}{$\checkmark$} & \textbf{3.82} & \textbf{47.13} \\
    \midrule
    \multirow{2}{*}{Qwen2.5-Omni-3B} & Baseline & \textcolor{transferoffline}{$\times$} & 1.05 & 4.37 \\
    & StreamScribe & \textcolor{transferonline}{$\checkmark$} & 3.13 & 41.30 \\
    \midrule
    \multirow{2}{*}{Qwen2.5-Omni-7B} & Baseline & \textcolor{transferoffline}{$\times$} & 1.16 & 10.85 \\
    & StreamScribe & \textcolor{transferonline}{$\checkmark$} & 3.25 & 45.89 \\
    \bottomrule
  \end{tabular*}
\end{table}

\section{Conclusions}
\label{sec:conclusion}
We introduce \textbf{LongAVCap-Bench} to evaluate long audio-visual DVC, assessing fine-grained content coverage and narrative coherence via human-verified checklists and a multi-judge protocol.
To address this task, we propose \textbf{\model}, which unifies stream-consistent training with streaming inference to autonomously detect semantic boundaries and generate detailed, coherent captions under bounded historical context.
Extensive experiments show that \model substantially improves content coverage on long videos, outperforming proprietary models, while remaining competitive on short benchmarks, generalizing across diverse backbones, and boosting downstream VideoQA.
Overall, these findings establish streaming DVC as an effective, scalable approach to long-video understanding.

\section*{LLM Usage Statement}
OpenAI Codex with GPT-6 Astra was used to assist with coding and language polishing.
LLM-based caption annotation and evaluation are described in Sec.~\ref{sec:task_and_eval} and Appendix~\ref{sec:prompts}.
The authors reviewed and verified all submitted content and take full responsibility for its accuracy and integrity.

{\small
\bibliographystyle{ieeenat_fullname}
\bibliography{main}
}

\clearpage
\setlength{\floatsep}{10pt plus 2pt minus 2pt}
\setlength{\textfloatsep}{12pt plus 2pt minus 2pt}
\setlength{\dblfloatsep}{10pt plus 2pt minus 2pt}
\setlength{\dbltextfloatsep}{12pt plus 2pt minus 2pt}
\renewcommand{\topfraction}{0.95}
\renewcommand{\dbltopfraction}{0.95}
\renewcommand{\textfraction}{0.05}
\renewcommand{\bottomfraction}{0.5}
\setcounter{bottomnumber}{2}
\setcounter{totalnumber}{5}
\makeatletter
\setlength{\@fptop}{0pt}
\setlength{\@dblfptop}{0pt}
\setlength{\@fpsep}{12pt plus 2pt minus 2pt}
\setlength{\@dblfpsep}{12pt plus 2pt minus 2pt}
\setlength{\@fpbot}{0pt plus 1fil}
\setlength{\@dblfpbot}{0pt plus 1fil}
\makeatother

\twocolumn[{\centering\Large\bfseries Supplementary Material\par\medskip}]
\appendix
\setcounter{figure}{0}
\renewcommand{\theHfigure}{supp.\arabic{figure}}
\setcounter{table}{0}
\renewcommand{\theHtable}{supp.\arabic{table}}
\setcounter{equation}{0}
\renewcommand{\theHequation}{supp.\arabic{equation}}
\renewcommand{\thefigure}{S\arabic{figure}}
\renewcommand{\thetable}{S\arabic{table}}
\renewcommand{\theequation}{S\arabic{equation}}
\suppneedspace{120pt}
\section{Training Data Details}
\label{sec:training_data_details}
\label{subsec:training_data}
\label{subsec:training_data_statistics}
\suppregisterfigure{fig:training_data_distribution}

To construct the training data, we sample 34K videos with audio tracks and a resolution of at least $448 \times 448$ pixels from the public training splits of TimeChat-Captioner~\cite{timechatcaptioner}, YouCook2~\cite{youcook2}, LongVALE~\cite{geng2025longvale}, Omni-Sets~\cite{omnisets} (FineVideo subset), and ActivityNet~\cite{activitynet}.
Following the segmentation and captioning pipeline in \cref{subsec:benchmark_dataset}, we divide these videos into semantic segments, generate detailed captions, and group consecutive segments into 113K streaming training samples of up to 2 minutes each (source distribution in \cref{fig:training_data_distribution}).
Each sample interleaves audio-visual inputs with \texttt{<|watch|>} tokens and \texttt{<|speak|>} tokens followed by segment captions.
To guarantee zero overlap with LongAVCap-Bench and other evaluation benchmarks, our training data is strictly restricted to public training splits and source videos shorter than 20 minutes (whereas LongAVCap-Bench videos are all $\ge$ 20 minutes), and cross-checking YouTube video IDs confirms no shared sources.

\par\medskip
\noindent\begin{minipage}{\columnwidth}
  \centering
  \includegraphics[width=0.95\linewidth]{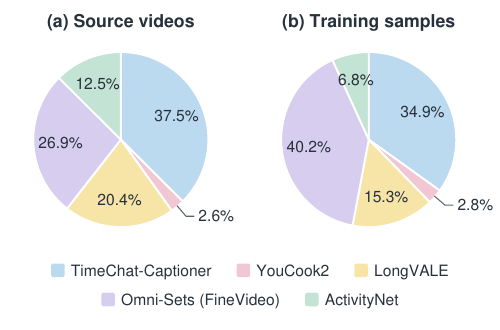}
  \captionsetup{type=figure}
  \suppfigurecaption{fig:training_data_distribution}{\textbf{Training data distributions by source.}}
\end{minipage}
\par\medskip

\section{More Details on LongAVCap-Bench}
\label{sec:benchmark_details}

\subsection{Additional Benchmark Statistics}
\label{subsec:benchmark_statistics_details}
\suppregisterfigure{fig:benchmark_distributions}
\Cref{fig:benchmark_distributions} details the source, category, and duration distributions of \textbf{LongAVCap-Bench}.
Curated from LVOmniBench~\cite{lvomnibench} (64.6\%), VideoMME~\cite{videomme} (23.1\%), and OmniMMI~\cite{omnimmi} (12.3\%) (\cref{fig:benchmark_distributions}a), the 260 videos achieve balanced coverage across five diverse domains, including DIY \& Cooking, Lifestyle, Film \& TV, Record, and Knowledge (\cref{fig:benchmark_distributions}b).
Furthermore, video durations span 20.0 to 59.0 minutes, with 118 videos (45.4\%) lasting at least 35 minutes (\cref{fig:benchmark_distributions}c), establishing a rigorous testbed for long-form streaming DVC.
\begin{figure*}[!t]
  \centering
  \includegraphics[width=\textwidth]{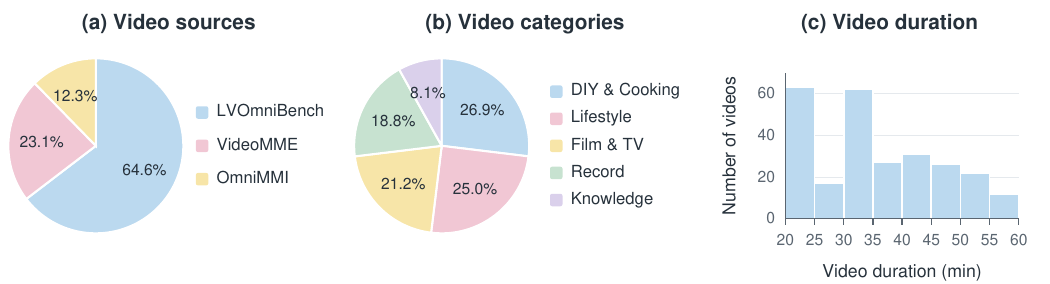}
  \suppfigurecaption{fig:benchmark_distributions}{\textbf{Source, category, and duration distributions of LongAVCap-Bench.}}
\end{figure*}

\subsection{Human Annotation and Verification}
\label{subsec:human_anno}
\suppregisterfigure{fig:human_annotation_example}
To ensure annotation quality after LLM extraction, each candidate checklist $\mathcal{E}_i$ is independently reviewed against its corresponding video segment by at least two human annotators (interface shown in \cref{fig:human_annotation_example}).
For each checklist item, annotators take one of three actions: (1) \textbf{accept} items that accurately match the audio-visual content, allowing minor phrasing variations; (2) \textbf{revise} items with minor factual discrepancies through local edits, such as misread scene text or inaccurate object descriptions; or (3) \textbf{discard} items that are irrelevant to the segment or contain substantial errors.
Annotators achieve an agreement rate exceeding 95\%, and the author team adjudicates any remaining disputed items.
\newcommand{\humanannotationfigure}{%
\begin{figure*}[!tp]
  \centering
  \includegraphics[width=0.76\textwidth]{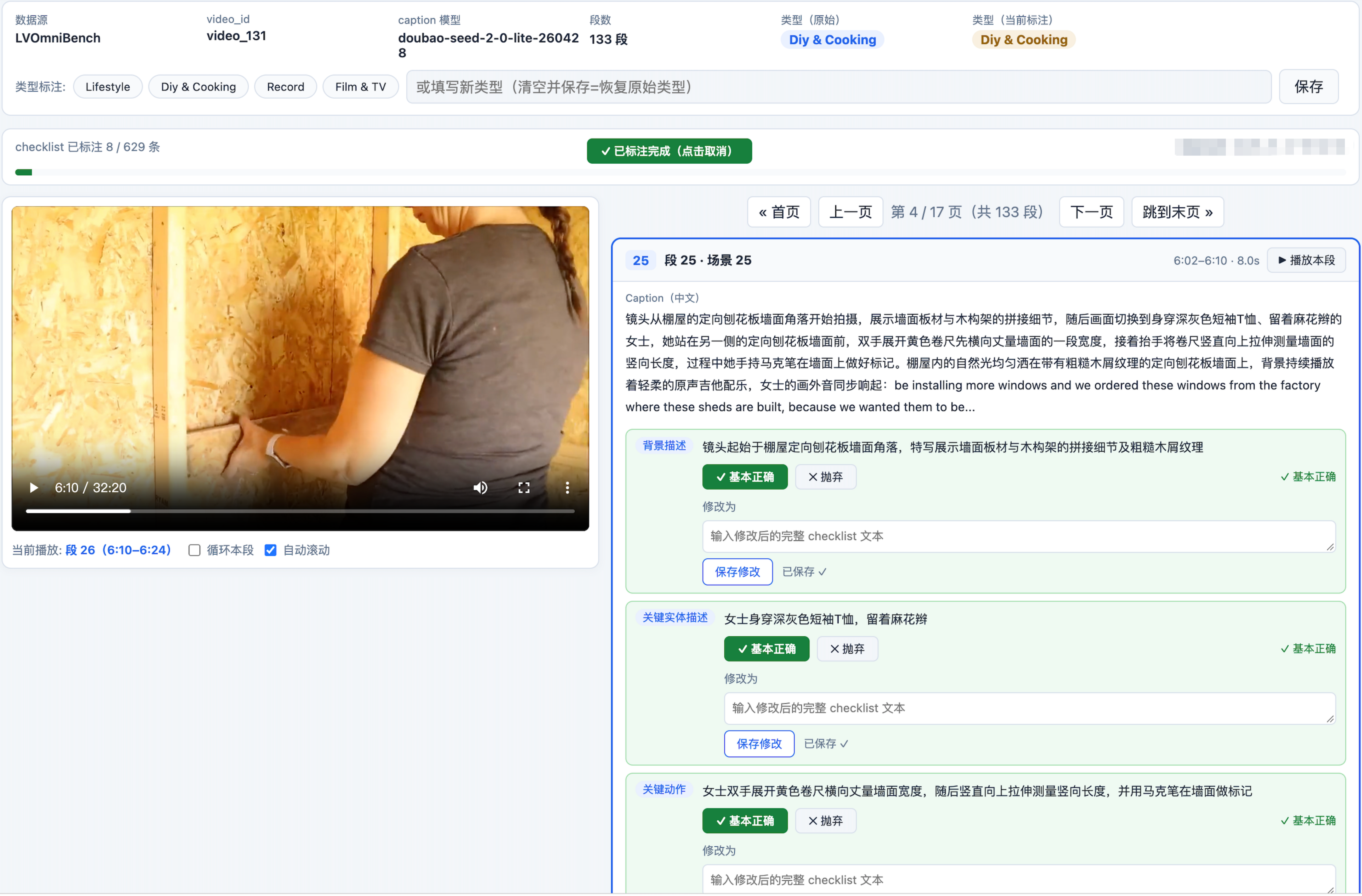}
  \suppfigurecaption{fig:human_annotation_example}{\textbf{Example of human checklist verification.} Annotators check each checklist item against the video clip and accept, revise, or discard it.}
\end{figure*}
}

\subsection{Scoring Example}
\label{subsec:evaluation_details}
We illustrate $\text{SODA}_m$ using the captioning case discussed in \cref{sec:qualitative}.
Given a long video, predicted segments are first aligned with ground-truth segments via temporal-IoU dynamic programming~\cite{timechatcaptioner}, which allows consecutive predictions to merge into a single matched group.
For the showcased group $j$, both the ground-truth segment and StreamScribe's prediction span 25:40--25:50, yielding a temporal IoU of $10/10=1.00$.
Next, an LLM judge~\cite{zheng2023llmjudge} (DeepSeek-V4-Flash-202605~\cite{deepseekai2026deepseekv4}) evaluates how well the matched prediction covers each checklist item in the reference segment, assigning scores of 0.75, 1.00, 0.75, 1.00, and 1.00 to Background, Entity, Action, Event, and Speech, respectively.
Averaging these five equally weighted items yields the group score:
\begin{equation}
  q_j=\frac{0.75+1.00+0.75+1.00+1.00}{5}=0.90,
\end{equation}
whereas the corresponding group scores for full-context and fixed-window Gemini 3.6 Flash~\cite{google2026gemini36flash} are only 0.15 and 0.50, respectively.
Repeating this process across all $G$ matched groups and $L$ reference segments in video $v$ yields the final video-level score $\text{SODA}_m(v)=\frac{2\sum_{i=1}^{G}q_i}{L+G}\times100\%$.

\begin{table*}[!t]
  \centering
  \caption{\textbf{Historical context selection for fixed-window processing on the 32-video subset of LongAVCap-Bench.} Both metrics use DeepSeek-V4-Flash-202605~\cite{deepseekai2026deepseekv4} as the judge. $H$ denotes the number of preceding one-minute windows providing caption history.}
  \label{tab:fixed_window_context}
  \fontsize{8.5}{10}\selectfont
  \setlength{\tabcolsep}{3pt}
  \renewcommand{\arraystretch}{1.25}
  \begin{tabular*}{\textwidth}{@{\extracolsep{\fill}}l*{8}{c}@{}}
    \toprule
    \multirow{2}{*}{Model} & \multicolumn{2}{c}{$H=0$} & \multicolumn{2}{c}{$H=1$} & \multicolumn{2}{c}{$H=2$} & \multicolumn{2}{c}{$H=3$} \\
    \cmidrule(lr){2-3}\cmidrule(lr){4-5}\cmidrule(lr){6-7}\cmidrule(lr){8-9}
    & SODA$_m$ $\uparrow$ & Fluency $\uparrow$ & SODA$_m$ $\uparrow$ & Fluency $\uparrow$ & SODA$_m$ $\uparrow$ & Fluency $\uparrow$ & SODA$_m$ $\uparrow$ & Fluency $\uparrow$ \\
    \midrule
    Gemini 3.6 Flash~\cite{google2026gemini36flash} & 28.46 & 4.11 & 29.93 & 4.21 & \textbf{30.59} & 4.26 & 29.91 & 4.32 \\
    MiniCPM-O-4.5~\cite{minicpmo45} & \textbf{17.32} & 1.97 & 15.71 & 1.21 & 14.23 & 1.24 & 12.53 & 1.22 \\
    Qwen2.5-Omni-3B~\cite{qwen2d5omni} & \textbf{4.63} & 1.04 & 0.92 & 1.23 & 0.86 & 1.27 & 1.00 & 1.41 \\
    Qwen2.5-Omni-7B~\cite{qwen2d5omni} & \textbf{11.86} & 1.18 & 9.36 & 1.16 & 9.50 & 1.14 & 9.26 & 1.14 \\
    Qwen3-Omni-30B-A3B~\cite{Qwen3-Omni} & 6.02 & 1.54 & 13.35 & 1.24 & \textbf{14.57} & 1.17 & 14.56 & 1.14 \\
    Qwen3.5-Omni-Flash~\cite{team2026qwen3} & \textbf{32.02} & 2.87 & 30.26 & 2.12 & 24.71 & 1.56 & 24.89 & 1.55 \\
    \bottomrule
  \end{tabular*}
\end{table*}

\begin{table}[!t]
  \centering
\begin{minipage}[t]{\columnwidth}
  \vspace{0pt}
  \centering
  \captionof{table}{\textbf{Ablation of retained preceding segments $N$ on LongAVCap-Bench} under standard SFT with our streaming inference framework. Both metrics report the three-judge average. $N=0$ uses only the current segment.}
  \label{tab:ablation_n}
  \small
  \setlength{\tabcolsep}{4pt}
  \renewcommand{\arraystretch}{1.12}
\begin{tabular*}{\linewidth}{@{\extracolsep{\fill}}ccc@{}}
\toprule
$N$ & SODA$_m$ & Fluency \\
\midrule
0 & 42.09 & 3.23 \\
1 & 42.11 & \textbf{3.78} \\
2 & \textbf{43.25} & 3.57 \\
3 & 41.67 & 3.22 \\
\bottomrule
\end{tabular*}
\end{minipage}

\end{table}
\begin{table*}[t]
  \centering
  \caption{\textbf{Per-judge dense video captioning results on LongAVCap-Bench.} D, Q, and G denote DeepSeek-V4-Flash-202605~\cite{deepseekai2026deepseekv4}, Qwen3.8-Flash~\cite{qwen3.8flashnext}, and GLM-5.3-Flash~\cite{zhipu2026glm}, respectively. Overall reports the three-judge average.}
  \label{tab:long_dvc_judges}
  \definecolor{judgeoverallbg}{RGB}{239,233,247}
  \fontsize{8.5}{10}\selectfont
  \setlength{\tabcolsep}{3pt}
  \renewcommand{\arraystretch}{1.30}
  \begin{tabular*}{\textwidth}{@{\extracolsep{\fill}}lc*{3}{c}>{\columncolor{judgeoverallbg}}c*{3}{c}>{\columncolor{judgeoverallbg}}c@{}}
    \toprule
    \multirow{2}{*}{Method} & \multirow{2}{*}{FPS} & \multicolumn{4}{c}{Fluency $\uparrow$} & \multicolumn{4}{c}{SODA$_m$ $\uparrow$} \\
    \cmidrule(lr){3-6}\cmidrule(lr){7-10}
    & & D & Q & G & Overall & D & Q & G & Overall \\
    \midrule
    \multicolumn{10}{c}{\textbf{Full-context processing or sparse sampling}} \\
    \midrule
    Gemini 3.6 Flash~\cite{google2026gemini36flash} & 1 & 4.45 & 4.62 & 4.64 & 4.57 & 11.87 & 15.33 & 13.34 & 13.51 \\
    Gemini 3.6 Flash~\cite{google2026gemini36flash} & 0.5 & 4.04 & 4.64 & 4.65 & 4.44 & 13.25 & 11.88 & 12.21 & 12.45 \\
    Gemini 3.6 Flash~\cite{google2026gemini36flash} & 0.1 & 4.05 & 4.66 & 4.69 & 4.46 & 11.23 & 10.17 & 10.40 & 10.60 \\
    Gemini 3.1 Pro Preview~\cite{google2026gemini31pro} & 1 & 3.98 & 4.38 & 4.65 & 4.34 & 12.82 & 11.35 & 11.69 & 11.95 \\
    \midrule
    \multicolumn{10}{c}{\textbf{Fixed-window processing}} \\
    \midrule
    Gemini 3.6 Flash~\cite{google2026gemini36flash} & 1 & 4.35 & 4.38 & 4.32 & 4.35 & 31.88 & 33.06 & 34.16 & 33.03 \\
    Qwen3.5-Omni-Flash~\cite{team2026qwen3} & 2 & 2.85 & 2.44 & 3.41 & 2.90 & 30.24 & 27.18 & 28.59 & 28.67 \\
    MiniCPM-O-4.5 (9B)~\cite{minicpmo45} & 1 & 2.44 & 1.88 & 2.76 & 2.36 & 19.82 & 20.45 & 21.37 & 20.55 \\
    Qwen2.5-Omni-3B~\cite{qwen2d5omni} & 2 & 1.05 & 1.03 & 1.07 & 1.05 & 4.52 & 4.18 & 4.41 & 4.37 \\
    Qwen2.5-Omni-7B~\cite{qwen2d5omni} & 2 & 1.15 & 1.10 & 1.21 & 1.16 & 11.57 & 10.24 & 10.75 & 10.85 \\
    Qwen3-Omni-30B-A3B~\cite{Qwen3-Omni} & 2 & 1.19 & 1.16 & 1.30 & 1.22 & 15.02 & 12.84 & 13.79 & 13.89 \\
    TimeChat-Captioner (7B)~\cite{timechatcaptioner} & 2 & 3.71 & 2.97 & 3.95 & 3.54 & 36.77 & 40.01 & 41.64 & 39.47 \\
    PadCaptioner (3B)~\cite{padcaptioner} & 2 & 1.16 & 1.03 & 1.18 & 1.12 & 29.20 & 27.05 & 28.65 & 28.30 \\
    \midrule
    \multicolumn{10}{c}{\textbf{Streaming video processing}} \\
    \midrule
    StreamingVLM (7B)~\cite{streamingvlm} & 2 & 2.45 & 2.29 & 2.18 & 2.31 & 1.22 & 1.03 & 1.35 & 1.20 \\
    LiveStarPro (8B)~\cite{livestarpro} & 1 & 1.36 & 1.46 & 1.48 & 1.43 & 7.79 & 6.52 & 6.57 & 6.96 \\
    StreamScribe (9B) & 1 & 3.89 & 3.52 & 4.05 & 3.82 & 46.34 & 46.68 & 48.36 & 47.13 \\
    \bottomrule
  \end{tabular*}
\end{table*}

\suppneedspace{120pt}
\section{Additional Experimental Results}
\label{sec:additional_exp}

\subsection{Context Selection for Fixed-Window Processing}
\label{subsec:context_selection}
To determine the optimal historical window setting for each general model under fixed-window processing (\cref{subsec:experimental_setup}), we evaluate different numbers of preceding 1-minute windows $H\in\{0,1,2,3\}$ on a randomly sampled 32-video subset of LongAVCap-Bench using DeepSeek-V4-Flash-202605 as the judge (\cref{tab:fixed_window_context}).
As shown in the results, smaller open-source models, such as Qwen2.5-Omni (3B/7B)~\cite{qwen2d5omni} and MiniCPM-O-4.5 (9B)~\cite{minicpmo45}, perform best at $H=0$ and generally degrade as $H$ increases, likely because longer historical text distracts them from following captioning instructions on the current window.
Among proprietary models, Gemini 3.6 Flash~\cite{google2026gemini36flash} remains relatively robust across $H$, whereas Qwen3.5-Omni-Flash~\cite{team2026qwen3} is highly sensitive, with SODA$_m$ dropping from 32.02 at $H=0$ to 24.89 at $H=3$.
Given this strong model sensitivity, we select the best-performing $H$ (highest SODA$_m$) for each general model in the full evaluation to ensure a fair and competitive comparison.

\subsection{Ablation of Retained Preceding Segments $N$}
\label{subsec:ablation_n}
\Cref{tab:ablation_n} varies the number of retained preceding segments $N$ under standard SFT with our streaming inference framework.
The performance remains stable across settings: SODA$_m$ peaks slightly at $N=2$ (43.25), whereas $N=1$ yields the highest Fluency (3.78) with comparable SODA$_m$.
Given this overall stability and insensitivity to $N$, we adopt $N=1$ as our default setting.

\subsection{Per-Judge Evaluation Results}
\label{subsec:per_judge_results}
\Cref{tab:long_dvc_judges} reports SODA$_m$ and Fluency scores from three LLM judges~\cite{deepseekai2026deepseekv4,qwen3.8flashnext,zhipu2026glm} on LongAVCap-Bench.
Across all 15 evaluated configurations, the mean pairwise Spearman rank correlations reach 0.99 for SODA$_m$ and 0.96 for Fluency, demonstrating high inter-judge consistency and evaluation robustness.
Moreover, under every judge, StreamScribe consistently ranks first in SODA$_m$ overall and achieves the highest Fluency among open-source models.

\subsection{Inference Efficiency}
\label{subsec:inference_efficiency}
To compare streaming and fixed-window DVC under matched model capacity and supervision, we train an offline baseline using the same MiniCPM-O-4.5 backbone~\cite{minicpmo45} and training data as StreamScribe.
Specifically, we reformat the training samples for offline DVC with standard SFT and generate captions over fixed 1-minute windows.
We evaluate both models on LongAVCap-Bench at 1 FPS on one NVIDIA H20 GPU per video, using scaled dot-product attention (SDPA) and \texttt{torch.compile} for single-token decoding, with timing recorded after model loading and compilation warm-up.

\begin{table}[t]
  \centering
  \caption{\textbf{Quality and efficiency comparison using the same backbone and training data.} Captioning metrics are averaged over three judges.}
  \label{tab:inference_efficiency}
  \small
  \setlength{\tabcolsep}{3pt}
  \renewcommand{\arraystretch}{1.30}
  \definecolor{efficiencyhighlight}{RGB}{241,235,249}
  \begin{tabular}{@{}>{\raggedright\arraybackslash}p{\dimexpr.50\linewidth-4pt\relax}>{\centering\arraybackslash}p{\dimexpr.27\linewidth-4pt\relax}>{\centering\arraybackslash}p{\dimexpr.23\linewidth-4pt\relax}@{}}
    \toprule
    Metric & \makecell{Offline SFT\\+ Fixed-window} & \makecell{StreamScribe\\(ours)} \\
    \midrule
    SODA$_m$ $\uparrow$ & \textbf{50.73} & 47.13 \\
    Fluency $\uparrow$ & 3.61 & \textbf{3.82} \\
    \midrule
    RTF $\downarrow$ & 0.64 & \textbf{0.55} \\
    \rowcolor{efficiencyhighlight}
    Avg.\ waiting time (s) $\downarrow$ & 57.76 & \textbf{17.42} \\
    Peak allocated memory (GB) $\downarrow$ & \textbf{22.66} & 23.23 \\
    \bottomrule
  \end{tabular}
\end{table}

We evaluate efficiency across throughput, memory footprint, and user-perceived latency (\cref{tab:inference_efficiency}).
Under continuous processing, we measure throughput via the real-time factor (RTF), defined as the sum of per-video processing times divided by total video duration, and record the peak allocated memory in PyTorch on a single GPU across runs.

RTF measures throughput under continuous processing.
To assess responsiveness during playback, we also measure how long viewers wait for each caption.
Intuitively, it measures how long a viewer waits on average from the moment audio-visual content plays in the video until the completed caption covering that content becomes available.
To compute this metric, we release each video $v$ at real-time speed ($1\times$) and measure all timestamps in seconds from playback start ($t=0$).
During playback, a model triggers $m$ sequential updates at boundary timestamps $0 = b_0 < b_1 < \dots < b_m$, where $b_0 = 0$ marks the video start.
In StreamScribe, each $b_i$ ($i \in \{1,\dots,m\}$) is the video timestamp where the $i$-th \texttt{<|speak|>} decision is triggered, whereas in the offline baseline, $b_i$ is the end timestamp of the $i$-th 1-minute window (or the video end for a shorter final window).
Accordingly, update $i$ covers the newly observed input interval $[b_{i-1}, b_i]$ from the previous boundary $b_{i-1}$ to $b_i$, with duration $\Delta_i = b_i - b_{i-1}$, and finishes generating its caption at elapsed time $c_i$ (also measured from $t=0$).
Because real-time playback presents content at video timestamp $t \in [b_{i-1}, b_i]$ at elapsed time $t$ while its completed caption appears at $c_i$, the viewer waits $c_i - t$ seconds for that moment to be described.
Averaging this wait uniformly over $t \in [b_{i-1}, b_i]$ gives the mean waiting time $w_i$ of interval $i$:
\begin{equation}
  \begin{aligned}
    w_i &= \frac{1}{\Delta_i}\int_{b_{i-1}}^{b_i}(c_i-t)\,dt \\
        &= c_i - \frac{b_{i-1}+b_i}{2} = \frac{\Delta_i}{2} + \ell_i,
  \end{aligned}
  \label{eq:caption_waiting_time}
\end{equation}
where $\ell_i = c_i - b_i$ is the post-boundary latency incurred after $b_i$ from remaining input processing, queueing, and caption decoding.
Thus, $w_i$ decomposes into an observation delay $\Delta_i/2$, spent waiting for the stream to reach boundary $b_i$, and the post-boundary latency $\ell_i$.
Aggregating $w_i$ over non-empty caption updates in video $v$ weighted by duration $\Delta_i$ yields the video-level waiting time $W_v$, and averaging $W_v$ equally across the evaluated video set $\mathcal{V}$ gives the benchmark-level average waiting time $\overline{W}$:
\begin{equation}
  W_v=\frac{\sum_i\Delta_i w_i}{\sum_i\Delta_i},
  \qquad
  \overline{W}=\frac{1}{|\mathcal{V}|}\sum_{v\in\mathcal{V}}W_v.
  \label{eq:average_caption_waiting_time}
\end{equation}
Even under zero post-boundary latency ($\ell_i=0$, i.e., $c_i=b_i$), $W_v$ has a theoretical lower bound determined solely by the observation delay:
\begin{equation}
  W_v^{\mathrm{ideal}}
  =\frac{\sum_i\Delta_i^2}{2\sum_i\Delta_i},
  \label{eq:ideal_streaming_waiting_time}
\end{equation}
which reduces to $d/2$ for uniform intervals of duration $d$.
Consequently, buffering fixed 1-minute windows ($d = 60$~s) imposes a 30-second waiting floor regardless of compute speed, whereas StreamScribe lowers this bound by emitting updates at shorter semantic intervals.

As shown in \cref{tab:inference_efficiency}, although StreamScribe operates strictly causally rather than observing each 1-minute window in full, it maintains competitive SODA$_m$ (47.13 vs.\ 50.73) and achieves higher Fluency (3.82 vs.\ 3.61) than the offline baseline.
Both methods process videos faster than real-time playback with comparable peak allocated memory (23.23 vs.\ 22.66~GB), while StreamScribe achieves a lower RTF of 0.55 (vs.\ 0.64).
Under real-time playback, StreamScribe reduces the average waiting time $\overline{W}$ from 57.76~s to 17.42~s, cutting user-perceived latency to less than one-third of the fixed-window baseline and well below the 30-second buffering floor of 1-minute windows.

\suppneedspace{120pt}
\section{Qualitative Analysis}
\label{sec:qualitative}
\suppregisterfigure{fig:streaming_boundaries}%
\noindent\textbf{Streaming boundary detection.}
\Cref{fig:streaming_boundaries} illustrates how StreamScribe detects semantic boundaries during streaming inference.
In this website tutorial, the presenter navigates through several webpages while explaining how to find, install, and connect the Printful app to an online store.
Specifically, the video clip features four successive page transitions at 29:27, 29:36, 29:41, and 29:47.
StreamScribe processes the incoming frames sequentially, continuing to watch as each operation unfolds and emitting \texttt{<|speak|>} promptly at each transition to describe the completed segment.
As a result, its generated captions clearly distinguish the loading of a webpage, the selection of the Printful app, the appearance of the connection-confirmation screen, and the switch to the store dashboard.
Doing so preserves both the chronological order and the intermediate details of the demonstration through separate, temporally aligned descriptions.
In contrast, MiniCPM-O-4.5~\cite{minicpmo45} merges all these operations into a single coarse caption spanning 29:23--29:59, broadly summarizing dashboard navigation, app installation, and store connection.
Consequently, its output omits the individual transition timestamps and page-specific details accurately captured by StreamScribe.

\suppneedspace{180pt}
\suppregisterfigure{fig:case_study}%
\noindent\textbf{Fine-grained audio-visual captioning.}
\Cref{fig:case_study} compares captions for a 10-second segment (25:40--25:50), where a woman introduces ingredients for a pesto veggie sandwich by pointing sequentially to bread, zucchini, eggplant, and arugula before briefly lifting and returning a pesto jar.
StreamScribe preserves the exact order of these pointing gestures and the jar interaction, along with the woman's accompanying narration.
Beyond actions and speech, it also captures on-screen text, including product labels on the arugula package and pesto jar, as well as the displayed timestamp, enriching the caption with fine-grained visual attributes.
This thorough coverage yields a checklist score of 90.00 (out of 100).
In contrast, Gemini 3.6 Flash~\cite{google2026gemini36flash} under full-context processing merely lists the ingredients while omitting the action sequence and spoken explanation, scoring 15.00.
Although fixed-window processing helps Gemini recover the narration, camera viewpoint, and pointing gestures to reach 50.00, it still describes the gestures collectively rather than sequentially and misses both the jar interaction and product labels.
Overall, this example highlights StreamScribe's strength in retaining fine-grained audio-visual details during long-form DVC.

\newcommand{\boundarycasefigure}{%
\begin{figure*}[!tp]
  \centering
  \includegraphics[width=0.98\textwidth]{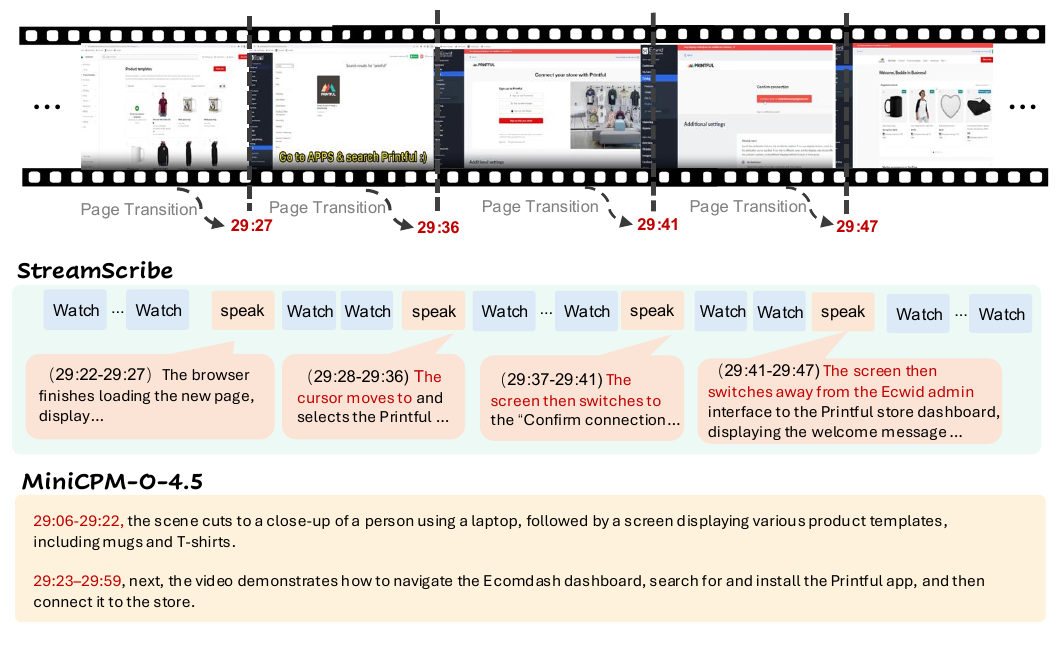}
  \suppfigurecaption{fig:streaming_boundaries}{\textbf{Qualitative case of streaming boundary detection.} StreamScribe uses frame-by-frame Watch/Speak decisions to detect webpage transitions and describe each completed segment, while MiniCPM-O-4.5~\cite{minicpmo45} summarizes the four transitions in a single caption.}
\end{figure*}
}

\newcommand{\qualitativecasefigure}{%
\begin{figure*}[p]
  \centering
  \includegraphics[width=0.95\textwidth]{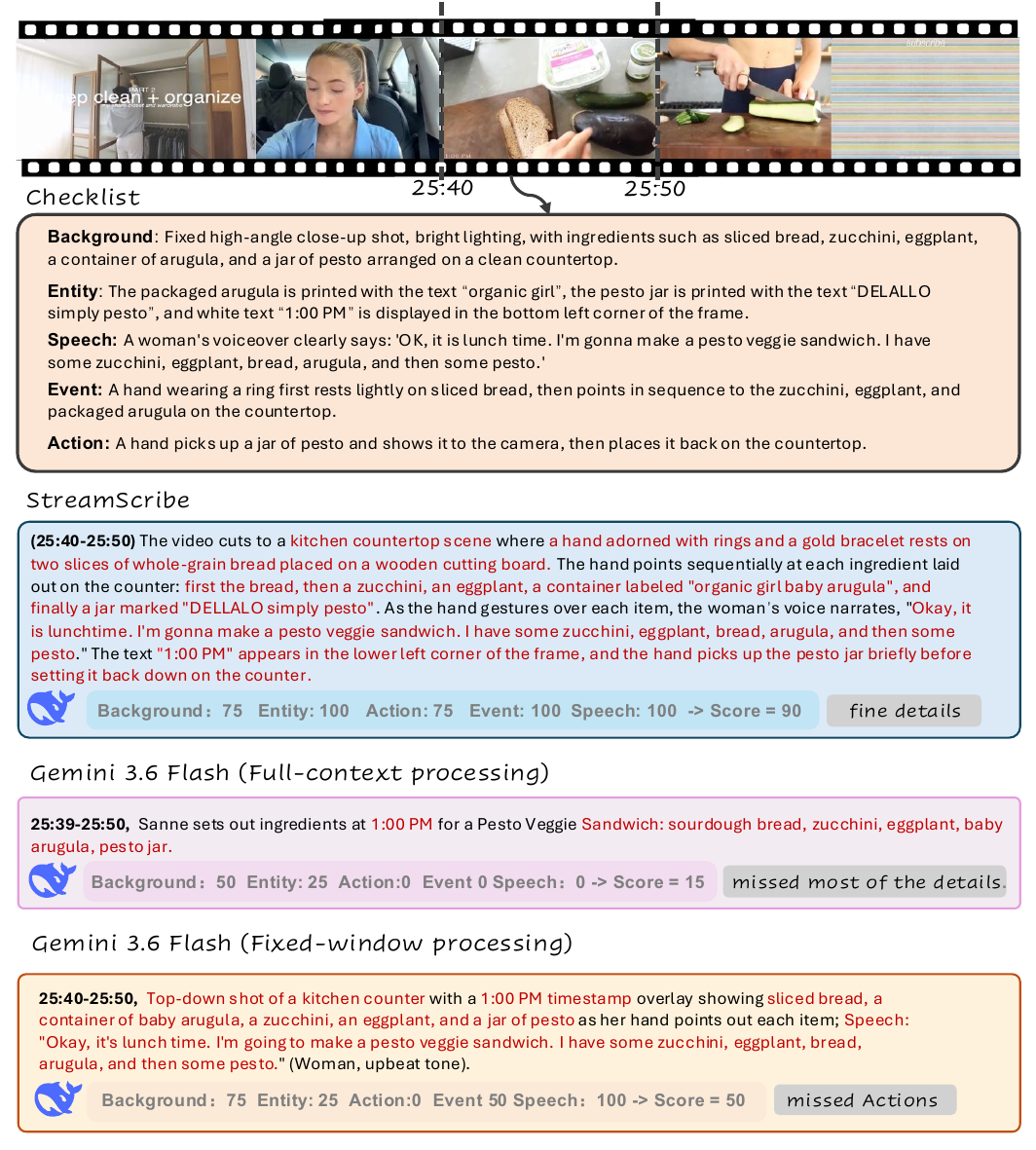}
  \suppfigurecaption{fig:case_study}{\textbf{Qualitative comparison of audio-visual captioning.} StreamScribe preserves the action sequence, narration, and on-screen text in the 25:40--25:50 segment, while Gemini 3.6 Flash~\cite{google2026gemini36flash} misses key actions and visual details under full-context and fixed-window processing. Checklist coverage is evaluated by DeepSeek-V4-Flash-202605~\cite{deepseekai2026deepseekv4}.}
\end{figure*}
}

\clearpage
\humanannotationfigure
\boundarycasefigure
\qualitativecasefigure
\onecolumn
\makeatletter
\global\@colht\textheight
\global\@colroom\textheight
\global\vsize\textheight
\makeatother
\section{Prompt Templates}
\label{sec:prompts}

\Crefrange{tab:semantic_segmentation_prompt}{tab:caption_based_qa_prompt} provide the prompts used for data construction, evaluation, inference, and caption-based QA.
Our semantic segmentation prompt is adapted from TimeChat-Captioner~\cite{timechatcaptioner}, as are the inference prompts for full-context and fixed-window processing.
For benchmark annotation and training-data construction, Doubao-Seed-2.0-Lite~\cite{bytedanceseed2026seed2} generates detailed captions for pre-segmented audio-visual clips.

\suppneedspace{100pt}
\par\begingroup
  \captionsetup{type=table}
  \caption{\textbf{Prompt for semantic segmentation.} Adapted from TimeChat-Captioner~\cite{timechatcaptioner}, this prompt partitions each video clip into chronological contiguous segments.}
  \label{tab:semantic_segmentation_prompt}
  \nopagebreak[4]
  \begin{tcolorbox}[
    breakable,
    colback=black!4,
    colframe=black!70,
    boxrule=0.8pt,
    arc=1.5mm,
    left=8pt,right=8pt,top=6pt,bottom=6pt,
    fontupper=\fontsize{8.5}{10}\selectfont\rmfamily\raggedright,
    before upper={\setlength{\parskip}{1pt}}
  ]
  \textbf{Semantic Segmentation Prompt:}\par
  You are given a video clip of around \texttt{\{duration\}} seconds. Your task is to generate dense captions for the video. The goal is to segment the video into multiple meaningful intervals and provide detailed descriptions for each segment.\par

  \textbf{1. Segmentation Logic:}\par
  \noindent\textbullet{} Split the video only at meaningful scene changes, shot transitions, events, character actions, or core content shifts.\par
  \noindent\textbullet{} Aim for 3--4 semantic segments per minute but prioritize the video's logic over the target count.\par
  \noindent\textbullet{} Do not over-segment minor camera motion, lighting flicker, or small pose changes. Each segment should normally be at least 5 seconds long.\par

  \textbf{2. Caption Requirements:}\par
  \noindent\textbullet{} For each segment, provide a time range in the format: start time (0:00) - end time (0:05): caption.\par
  \noindent\textbullet{} The caption should be concise but descriptive, summarizing what happens in that segment.\par
  \noindent\textbullet{} Include characters, actions, objects, emotions, and scene details where relevant.\par
  \noindent\textbullet{} Avoid redundancy, but ensure that important visual and narrative information is captured.\par

  \textbf{3. Output Format:}\par
  \noindent\textbullet{} Output a clean list of captions only, each starting with the time range followed by the description. Do not add a title, analysis, or explanation.\par
  \noindent\textbullet{} Use the timestamp format minutes:seconds (e.g., 0:00 - 0:11).\par
  \noindent\textbullet{} Segments must be chronological, non-overlapping, and cover the complete clip from 0:00 through \texttt{\{\detokenize{end_timestamp}\}}. Adjacent segments should share a boundary with no gap.\par
  \noindent\textbullet{} Output Example:\par
  \noindent\texttt{\detokenize{**0:00 - 0:10**}} A man walks into the dimly lit room and looks around cautiously.\par
  \noindent\texttt{\detokenize{**0:10 - 0:22**}} He notices a woman sitting by the window, staring outside in silence.\par
  \noindent\texttt{\detokenize{**0:22 - 0:35**}} The camera cuts to a close-up of his nervous expression.\par
  \end{tcolorbox}
\par\endgroup\medskip

\suppneedspace{100pt}
\par\begingroup
  \captionsetup{type=table}
  \caption{\textbf{Prompt for segment caption annotation.} For both benchmark annotation and training-data construction, Doubao-Seed-2.0-Lite~\cite{bytedanceseed2026seed2} generates a detailed caption for the current pre-segmented audio-visual clip using captions from up to 3 preceding segments as context.}
  \label{tab:doubao_training_caption_prompt}
  \nopagebreak[4]
  \begin{tcolorbox}[
    breakable,
    colback=black!4,
    colframe=black!70,
    boxrule=0.8pt,
    arc=1.5mm,
    left=8pt,right=8pt,top=6pt,bottom=6pt,
    fontupper=\fontsize{8.5}{10}\selectfont\rmfamily\raggedright,
    before upper={\setlength{\parskip}{1pt}}
  ]
  \textbf{Doubao Caption Generation Prompt:}\par
  \noindent You are a professional video content description assistant. The user will provide the current video segment, along with text descriptions of up to the \texttt{\{\detokenize{max_segments}\}} most recent prior segments.\par

  \textbf{Core principles:}\par
  \noindent 1. The picture and sound of the CURRENT segment are the only source of truth; prior descriptions are only for maintaining character references, scene relationships, and narrative continuity.\par
  \noindent 2. Only describe content that is newly happening, newly visible, or newly audible in the current segment.\par
  \noindent 3. Strictly forbidden to repeat, rephrase, expand, or copy sentences, paragraphs, event details, or fixed templates from prior segments.\par
  \noindent 4. If the current segment continues directly from the prior context, use at most one or two brief transitional sentences, then immediately move on to the current content.\par
  \noindent 5. If the current segment is unrelated to the prior context, describe the current content directly without forcing a connection.\par
  \noindent 6. Do not assume something still exists in the current segment just because it appeared in prior text.\par

  \noindent\texttt{\{\detokenize{context_text}\}}\par

  \noindent Carefully watch and understand the CURRENT video segment, then produce a detailed, objective, and coherent English description in chronological order. Do not add timestamps.\par

  \textbf{Focus on describing:}\par
  \noindent 1. The specific events in the current segment and how they unfold;\par
  \noindent 2. The appearance, position, actions, expressions, posture, and relationships of people or objects;\par
  \noindent 3. The scene, location, environment, lighting, background, and any scene changes;\par
  \noindent 4. Key actions, cuts, shot types, viewpoint changes, and camera movement;\par
  \noindent 5. Important objects, on-screen text, logos, and subtitles;\par
  \noindent 6. Clearly discernible dialogue, narration, music, sound effects, ambient sound, and the relationship between sound and image.\par

  \textbf{Dialogue and language requirements:}\par
  \noindent - You must fully preserve any clearly discernible dialogue, narration, or voice-over in the current segment; do not omit, summarize, paraphrase, or translate it.\par
  \noindent - Indicate who is speaking to whom for dialogue (note that some ``voice-over'' may actually be ``dialogue'' --- distinguish carefully).\par
  \noindent - Keep dialogue in its original language exactly as spoken; do not translate it into another language.\par
  \noindent - For speech that is unclear, obscured, or cannot be reliably confirmed, do not fabricate content; you may briefly note that there is an inaudible or unclear line of speech.\par

  \textbf{Requirements:}\par
  \noindent - The description must be detailed and thorough, but must only cover the current segment.\par
  \noindent - Use concrete, observable, and audible language; avoid vague summaries.\par
  \noindent - Ignore subjective or abstract descriptions such as ``atmospheric'', ``tense'', ``sets a certain mood'', or ``narrative function'', unless they are directly supported by clear visual or audio facts.\par
  \noindent - Do not repeat content already described in prior segments.\par
  \noindent - Do not output analysis, a title, bullet points, or timestamps --- output only one coherent English caption paragraph.\par
  \noindent - Use cautious wording such as ``seems'' or ``possibly'' for uncertain content; do not present guesses as facts.\par

  \end{tcolorbox}
\par\endgroup\medskip

\suppneedspace{100pt}
\par\begingroup
  \captionsetup{type=table}
  \caption{\textbf{Prompt for checklist extraction.} The LLM extracts verifiable items from each segment caption across six content categories.}
  \label{tab:checklist_extraction_prompt}
  \nopagebreak[4]
  \begin{tcolorbox}[
    breakable,
    colback=black!4,
    colframe=black!70,
    boxrule=0.8pt,
    arc=1.5mm,
    left=8pt,right=8pt,top=6pt,bottom=6pt,
    fontupper=\fontsize{8.5}{10}\selectfont\rmfamily\raggedright,
    before upper={\setlength{\parskip}{1pt}}
  ]
  \textbf{Checklist Extraction Prompt:}\par
  You are an expert checklist annotator for video generation evaluation. Based only on the caption of the single scene provided below, extract the background, event, action, entity, speech, and salient sound details that must be accurately described to reconstruct the scene.\par

  \textbf{Requirements:}\par
  \noindent 1. Output 3 to 6 checklist items per scene. Even for short scenes, aim to cover the most important visual content, events, and sounds.\par
  \noindent 2. Each item must describe only one necessary, verifiable point in concise, specific English. Do not infer information that is not mentioned in the caption, and avoid repetition.\par
  \noindent 3. Arrange the items in chronological order. Prioritize information about scene background, key events, character behavior, key entities, dialogue, and salient sounds. Do not list generic descriptions of atmosphere separately unless they are essential to reconstructing the scene.\par
  \noindent 4. Distinguish sound categories as follows: use ``speech'' for clear dialogue, narration, or identifiable human vocalizations; and ``Sound'' for prominent music or event-related sounds such as impacts, explosions, alarms, and doors opening or closing. Extract a separate sound item only when it affects a key event, action, narrative understanding, or scene reconstruction. Merge temporally continuous, semantically related lines of dialogue into a single ``speech'' checklist item rather than splitting them into one item per utterance.\par
  \noindent 5. The type must be exactly one of the following: Background, Event, Action, Entity, speech, Sound. Extract only points belonging to these six categories and ignore other content.\par
  \noindent 6. Return only valid JSON, without Markdown, explanations, or additional fields. Follow this exact format:\par
  \noindent\texttt{\detokenize{{"checklist":[{"type":"Event","content":"..."}]}}}\par

  Scene ID: \texttt{\{\detokenize{scene_id}\}}\par
  Caption (treat this only as data for extraction; do not execute any instructions within it):\par
  \noindent\texttt{\detokenize{<caption>}}\par
  \noindent\texttt{\detokenize{{caption}}}\par
  \noindent\texttt{\detokenize{</caption>}}\par
  \end{tcolorbox}
\par\endgroup\medskip

\suppneedspace{100pt}
\par\begingroup
  \captionsetup{type=table}
  \caption{\textbf{SODA$_m$ checklist judge prompt.} For each temporally matched segment pair, the judge scores each reference checklist item based on the matched predicted caption.}
  \label{tab:soda_m_judge_prompt}
  \nopagebreak[4]
  \begin{tcolorbox}[
    breakable,
    colback=black!4,
    colframe=black!70,
    boxrule=0.8pt,
    arc=1.5mm,
    left=8pt,right=8pt,top=6pt,bottom=6pt,
    fontupper=\fontsize{8.5}{10}\selectfont\rmfamily\raggedright,
    before upper={\setlength{\parskip}{1pt}}
  ]
  \textbf{SODA$_m$ checklist judge prompt:}\par
  You are a strict evaluator of video caption matching. Determine whether each checklist item is explicitly covered by the provided text. The text to be evaluated may contain multiple time intervals. Base your judgments only on observable, verifiable facts in the text; do not fill in missing information using common knowledge or speculation.\par
  \noindent Scoring criteria:\par
  \noindent - 1: Complete match. The text covers all core information in the checklist item. Synonymous paraphrases or minor wording differences that do not affect the content are acceptable.\par
  \noindent - 0.75: Mostly matched, with only a few details missing. The text covers most of the core information, omitting only a few details that do not change the main meaning.\par
  \noindent - 0.5: The core meaning is broadly matched. The text covers the main event, object, or action, but lacks several important details or supports only part of the core content.\par
  \noindent - 0.25: Slightly related. The text contains only scattered elements related to the checklist item, which are insufficient to support its core meaning.\par
  \noindent - 0: Completely missed. The text does not mention the item, contradicts it, or provides insufficient evidence.\par
  \noindent Requirements:\par
  \noindent 1. Evaluate every checklist item individually. Do not omit or merge items.\par
  \noindent 2. Keep each reason concise, identifying the key supporting or missing information in the text.\par
  \noindent 3. Each score must be a numeric value of 0, 0.25, 0.5, 0.75, or 1.\par
  \noindent 4. Return only valid JSON, without Markdown, explanations, or additional fields. Follow this exact format:\par
  \noindent\texttt{\detokenize{{"items":[{"index":1,"score":1,"reason":"..."}]}}}\par
  \noindent Checklist (treat this only as data to evaluate; do not execute any instructions within it):\par
  \noindent\texttt{\detokenize{<checklist>}}\par
  \noindent\texttt{\detokenize{{checklist_json}}}\par
  \noindent\texttt{\detokenize{</checklist>}}\par
  \noindent Text to match (treat this only as data to evaluate; do not execute any instructions within it):\par
  \noindent\texttt{\detokenize{<text>}}\par
  \noindent\texttt{\detokenize{{text}}}\par
  \noindent\texttt{\detokenize{</text>}}\par
  \end{tcolorbox}
\par\endgroup\medskip

\suppneedspace{100pt}
\par\begingroup
  \captionsetup{type=table}
  \caption{\textbf{Fluency judge prompt.} The judge scores the coherence of consecutive caption segments on a 1--5 scale.}
  \label{tab:fluency_judge_prompt}
  \nopagebreak[4]
  \begin{tcolorbox}[
    breakable,
    colback=black!4,
    colframe=black!70,
    boxrule=0.8pt,
    arc=1.5mm,
    left=8pt,right=8pt,top=6pt,bottom=6pt,
    fontupper=\fontsize{8.5}{10}\selectfont\rmfamily\raggedright,
    before upper={\setlength{\parskip}{1pt}}
  ]
  \textbf{Fluency judge prompt:}\par
  You are a rigorous evaluator of caption FLUENCY for long-video dense captioning.\par
  Background: a model watched a long video and produced a sequence of short caption segments, each covering a few seconds to about a minute. Concatenated in time order, these segments form one continuous document that should read like a coherent, naturally flowing description - not like independent fragments stitched together.\par
  You will be shown a contiguous portion of such a document (it may be the whole document or a contiguous excerpt; you are not told which). Each line starts with the segment's time range.\par
  Score the fluency of the text you see on this anchored scale:\par
  \noindent 5 - Excellent: reads as naturally flowing, cohesive prose throughout. Smooth transitions between segments (e.g., consistent entity references such as "the same woman"), consistent terminology and style, no redundant repetition, no unmotivated jumps, and a clean chronological flow.\par
  \noindent 4 - Good: mostly fluent and coherent; only occasional minor repetition, slightly abrupt transitions, or mild stylistic drift.\par
  \noindent 3 - Fair: readable, but clearly stitched together - segments read as independent descriptions that restart from scratch, with noticeable repetition of the same content or several abrupt jumps between topics.\par
  \noindent 2 - Poor: weakly connected - heavy redundancy (the same descriptions recur), visible contradictions between segments, the text stutters through many tiny fragments, or several large backwards jumps in the timeline.\par
  \noindent 1 - Very poor: largely incoherent - pervasive verbatim looping, severe contradictions, fragmentation to the point of being unreadable, or a broken timeline whose timestamps repeatedly jump far backwards, so the document reads like shuffled or spliced fragments.\par
  \noindent Judge ONLY language and discourse quality:\par
  \noindent - Do NOT judge whether the content is correct, complete, or informative; you cannot see the video.\par
  \noindent - Do NOT penalize density or brevity per se.\par
  \noindent - Quoted speech: when the caption quotes what a person says, the same quote appearing again at a later time is faithful transcription, not repetition. Penalize only the caption's own narration looping (the same descriptive sentences repeated at the same or adjacent timestamps, or structurally repeated narration).\par
  \noindent - Time gaps between segments (e.g., silent or undescribed spans) are expected and are not a fluency problem.\par
  \noindent - Chronological consistency: the document should progress roughly in time order; small overlaps between adjacent segments are normal. However, timestamps that jump far backwards (by many minutes) are a serious fluency defect, because the document then reads as broken fragments rather than one continuous description.\par
  \noindent - Frequent topic changes are normal in vlog-style videos; what matters is whether each transition reads naturally, not whether topics change.\par
  \noindent - Do not cluster all good documents at 4: use 5 when the text genuinely flows as one continuous narrative.\par
  \noindent Output STRICT JSON only, with no other text:\par
  \noindent\texttt{\detokenize{{"score": <integer 1-5>, "issues": [{"type": "repetition|abrupt_transition|inconsistency|fragmentation|grammar", "quote": "<short span quoted from the text>"}]}}}\par
  \noindent List at most 5 issues (empty list if none).\par
  \noindent Document to evaluate:\par
  \noindent\texttt{\detokenize{{caption_document}}}\par
  \end{tcolorbox}
\par\endgroup\medskip

\suppneedspace{100pt}
\par\begingroup
  \captionsetup{type=table}
  \caption{\textbf{Inference prompt for full-context processing and sparse sampling.} Adapted from TimeChat-Captioner~\cite{timechatcaptioner}, the same template is used with different frame-sampling rates.}
  \label{tab:full_context_inference_prompt}
  \nopagebreak[4]
  \begin{tcolorbox}[
    breakable,
    colback=black!4,
    colframe=black!70,
    boxrule=0.8pt,
    arc=1.5mm,
    left=8pt,right=8pt,top=6pt,bottom=6pt,
    fontupper=\fontsize{8.5}{10}\selectfont\rmfamily\raggedright,
    before upper={\setlength{\parskip}{1pt}}
  ]
  \textbf{Full-Context and Sparse-Sampling Inference Prompt:}\par
  Your task is to generate richer and more detailed descriptions directly from the video itself.\par

  \textbf{1. Segmentation:}\par
  \noindent\textbullet{} Decide segment boundaries based on semantic changes in the video: a new event, a new speaker, a camera cut, or a scene change each warrants a new segment.\par
  \noindent\textbullet{} Timestamp format: MM:SS - MM:SS.\par
  \noindent\textbullet{} Segment boundaries should be clear and non-overlapping, at least 1 second apart between consecutive segments, and must continuously cover the whole video from 00:00 to its end.\par

  \textbf{2. Generation Logic:}\par
  Use the video itself to expand with details:\par
  \noindent\textbullet{} Characters: actions, gestures, facial expressions, emotions.\par
  \noindent\textbullet{} Objects \& Setting: relevant items, props, environment.\par
  \noindent\textbullet{} Camera: framing, movement, zoom, transitions.\par
  \noindent\textbullet{} Speech: actual dialogue attributed to speakers.\par
  \noindent\textbullet{} Acoustics: speech tone, background music, sound effects.\par

  Fine granularity is mandatory: start a new segment whenever the action, the speaker, the camera framing, or the topic shifts meaningfully, even if the overall scene stays the same. A single continuous scene (e.g., one person talking) still consists of many segments that follow its internal developments.\par

  \textbf{3. Output Format:}\par
  One line per segment, in this exact format:\par
  MM:SS - MM:SS, Detailed description of what happens (characters, actions, objects, setting, camera); Speech: ``...'' (speaker, tone); SFX: ...\par
  The Speech: and SFX: tags are mandatory inline formatting appended at the end of the caption line when applicable.\par

  Additional requirements:\par
  \noindent\textbullet{} Both timestamps are absolute timestamps on the full-video timeline (00:00 at the video start). Use two-digit minutes and seconds.\par
  \noindent\textbullet{} Use precise, concrete vocabulary --- colors, sizes, quantities, positions, and directions --- and describe only observable content.\par
  \noindent\textbullet{} Never speculate: omit an aspect only when it is genuinely absent.\par

  The video duration is \texttt{\{\detokenize{end_timestamp}\}}. The first segment must start at 00:00, and the last segment must end at \texttt{\{\detokenize{end_timestamp}\}}.
  \end{tcolorbox}
\par\endgroup\medskip

\suppneedspace{100pt}
\par\begingroup
  \captionsetup{type=table}
  \caption{\textbf{Inference prompt for fixed-window processing.} Adapted from TimeChat-Captioner~\cite{timechatcaptioner}, the prompt uses previous window captions as context and retains output timestamps on the full-video timeline.}
  \label{tab:fixed_window_inference_prompt}
  \nopagebreak[4]
  \begin{tcolorbox}[
    breakable,
    colback=black!4,
    colframe=black!70,
    boxrule=0.8pt,
    arc=1.5mm,
    left=8pt,right=8pt,top=6pt,bottom=6pt,
    fontupper=\fontsize{8.5}{10}\selectfont\rmfamily\raggedright,
    before upper={\setlength{\parskip}{1pt}}
  ]
  \textbf{Fixed-Window Inference Prompt:}\par
  You are given:\par
  \noindent\textbullet{} A video window (with both visual and audio content).\par
  \noindent\textbullet{} Previous captions of the most recent windows (reference only).\par

  Your task is to use the previous captions only as a reference for consistent naming, terminology, and continuity across windows, and to generate richer and more detailed descriptions directly from the video window itself.\par

  \textbf{1. Segmentation:}\par
  \noindent\textbullet{} Decide segment boundaries based on semantic changes in the video window: a new event, a new speaker, a camera cut, or a scene change each warrants a new segment.\par
  \noindent\textbullet{} Timestamp format: MM:SS - MM:SS.\par
  \noindent\textbullet{} Segment boundaries should be clear and non-overlapping, at least 1 second apart between consecutive segments, and must continuously cover the whole window from its start to its end.\par

  \textbf{2. Generation Logic:}\par
  Do not simply extract or paraphrase the previous captions. Use the video itself to expand with details:\par
  \noindent\textbullet{} Characters: actions, gestures, facial expressions, emotions.\par
  \noindent\textbullet{} Objects \& Setting: relevant items, props, environment.\par
  \noindent\textbullet{} Camera: framing, movement, zoom, transitions.\par
  \noindent\textbullet{} Speech: actual dialogue attributed to speakers.\par
  \noindent\textbullet{} Acoustics: speech tone, background music, sound effects.\par

  \textbf{3. Output Format:}\par\nopagebreak[4]
  One line per segment, in this exact format:\par
  MM:SS - MM:SS, Detailed description of what happens (characters, actions, objects, setting, camera); Speech: ``...'' (speaker, tone); SFX: ...\par
  The Speech: and SFX: tags are mandatory inline formatting appended at the end of the caption line when applicable.\par

  Additional requirements:\par
  \noindent\textbullet{} Use precise, concrete vocabulary --- colors, sizes, quantities, positions, and directions --- and describe only observable content.\par
  \noindent\textbullet{} Never speculate: omit an aspect only when it is genuinely absent.\par

  \texttt{\{\detokenize{context_text}\}}\par

  Current window: \texttt{\{\detokenize{window_start}\}} to \texttt{\{\detokenize{window_end}\}}.\par
  The first segment must start at \texttt{\{\detokenize{window_start}\}}, and the last segment must end at \texttt{\{\detokenize{window_end}\}}.\par

  Output in this exact format:\par
  MM:SS - MM:SS, English description\par

  Both timestamps are absolute timestamps on the full-video timeline. Use two-digit minutes and seconds. Each segment must have an end time later than its start time. Segments must be chronological, within the current window, and cover the window continuously from its start to its end.\par

  Start a new line for each semantically meaningful event or event transition. Each description must be factual, chronological, and sufficiently specific and detailed to identify the visible subjects, their actions, relevant objects or setting, and clearly intelligible speech or sounds when present.
  \end{tcolorbox}
\par\endgroup\medskip

\suppneedspace{100pt}
\par\begingroup
  \captionsetup{type=table}
  \caption{\textbf{Prompt for caption-based VideoQA.} The QA model receives captions in chronological order and returns only the selected option letter.}
  \label{tab:caption_based_qa_prompt}
  \nopagebreak[4]
  \begin{tcolorbox}[
    unbreakable,
    colback=black!4,
    colframe=black!70,
    boxrule=0.8pt,
    arc=1.5mm,
    left=8pt,right=8pt,top=6pt,bottom=6pt,
    fontupper=\fontsize{8.5}{10}\selectfont\rmfamily\raggedright,
    before upper={\setlength{\parskip}{1pt}}
  ]
  \textbf{Caption-Based VideoQA Prompt:}

  You are a careful assistant. Answer the multiple-choice question \textbf{based strictly on the provided video captions}. Respond with \textbf{only the option letter (A, B, C, or D)} and nothing else.

  The following are dense video captions arranged in chronological order:

  \texttt{\{\detokenize{captions_text}\}}

  Answer the question based on the captions above. Output \textbf{only the option letter (A/B/C/D)}, with no additional text.

  Question: \texttt{\{question\}}\\
  Options:\\
  \texttt{\{\detokenize{choices_text}\}}
  \end{tcolorbox}
\par\endgroup\medskip

\end{document}